\documentclass{article}

\usepackage{PRIMEarxiv}

\usepackage[utf8]{inputenc}
\usepackage[T1]{fontenc}
\usepackage{url}
\usepackage{booktabs}
\usepackage{amsfonts}
\usepackage{nicefrac}
\usepackage{microtype}
\usepackage{fancyhdr}
\usepackage{graphicx}

\usepackage{amsmath}
\usepackage{amssymb}
\usepackage{bm}

\usepackage{multirow}
\usepackage{tabularx}
\usepackage{array}

\usepackage{caption}
\usepackage{subcaption}
\usepackage{float}

\usepackage{algorithm}
\usepackage{algorithmic}

\usepackage{xcolor}
\usepackage{enumitem}
\usepackage{listings}

\usepackage[numbers,sort&compress]{natbib}
\usepackage[hidelinks]{hyperref}

\title{CardioPEGM: Motion-Aware Masked Pretraining and
Phase-Event Gated Memory for Echocardiographic Video Segmentation}

\author{
    \href{https://orcid.org/0000-0002-3677-3596}
    {Xiyuan Wang}$^{\dagger}$,
    \href{https://orcid.org/0009-0009-5111-3260}
    {Xinran Chen}$^{\dagger}$ \\
    School of Biological Science and Medical Engineering \\
    Southeast University \\
    Nanjing \\
    \texttt{\{\href{mailto:230249082@seu.edu.cn}{230249082},
    \href{mailto:220267029@seu.edu.cn}{220267029}\} @seu.edu.cn} \\
    \AND
    Junkai Liu \\
    School of Engineering, \\
    College of Engineering and Physical Sciences \\
    University of Birmingham \\
    Birmingham \\
    \href{mailto:jxl1920@student.bham.ac.uk}
    {\texttt{jxl1920@student.bham.ac.uk}} \\
    \And
    Hang Yang \\
    School of Biological Science \\
    and Medical Engineering \\
    Southeast University \\
    Nanjing \\
    \href{mailto:230258352@seu.edu.cn}
    {\texttt{230258352@seu.edu.cn}} \\
    \AND
    \href{https://orcid.org/0000-0001-5701-0857}
    {Chuan Chen}$^{*}$ \\
    School of Biological Science \\
    and Medical Engineering \\
    Southeast University \\
    Nanjing \\
    \href{mailto:chuanchen@seu.edu.cn}
    {\texttt{chuanchen@seu.edu.cn}} \\
    \And
    Feng Yin$^{*}$ \\
    School of Biological Science \\
    and Medical Engineering \\
    Southeast University \\
    Nanjing \\
    \href{mailto:yinfeng@seu.edu.cn}
    {\texttt{yinfeng@seu.edu.cn}} \\
}

\makeatletter
\hypersetup{pdftitle={\@title}}

\newcommand{\maketitlesupplementary}{%
    \thispagestyle{empty}%
    \begingroup
        \def\@author{Supplementary Material}%
        \@maketitle
    \endgroup
    \suppressfloats[t]
}
\makeatother

\begin{document}

\maketitle

\begingroup
    \renewcommand{\thefootnote}{\fnsymbol{footnote}}
    \footnotetext[2]{These authors contributed equally to this work.}
    \footnotetext[1]{Corresponding authors.}
\endgroup

\suppressfloats[t]

\begin{abstract}
Echocardiographic video segmentation is essential for cardiac functional
assessment but remains challenging under degraded image quality and limited
temporal supervision. Cardiac deformation requires timely adaptation to
changing anatomy, whereas speckle noise and boundary dropout can make current
observations unreliable. This creates a tension between retaining useful
historical information and incorporating new anatomical evidence. We propose
CardioPEGM, a framework that couples deformation-sensitive representation
learning with event-guided recurrent memory. The Echocardiographic Contrastive
Temporal Masked Autoencoder (ECTMAE) pretrains a frame-wise 2D encoder through
motion-aware tube masking guided by end-diastolic (ED) and end-systolic (ES)
frame differences, masked reconstruction, and forward--reverse temporal
contrastive learning. Phase-Event Gated Memory (PEGM) then extracts positive
and negative feature-change events from normalized adjacent-frame
representations to guide selective memory writing. The spatial distribution
of these events reweights the contribution of object-aware features, while
their aggregate response regulates the input gate of a stabilized mLSTM
matrix memory. Together, these components connect local temporal changes
with the spatial contribution and overall strength of memory updates,
integrating current evidence with historical representations without
requiring dense motion estimation. CardioPEGM achieves 94.76\% Dice and
2.94\,mm HD95 on CAMUS, and 93.48\% Dice and 2.77\,pixel HD95 on
EchoNet-Dynamic.
\end{abstract}

\section{Introduction}
\label{sec:intro}

Echocardiography is widely used for cardiovascular assessment because it is non-ionizing, portable, cost-effective, and capable of real-time cardiac imaging \cite{1,WANG2026132287}. Accurate segmentation of the left ventricle (LV) at ED/ES supports the estimation of left ventricular ejection fraction (LVEF), a key indicator of systolic function. Automating this process can reduce manual workload and observer variability, and further support AI-assisted cardiac functional assessment and diagnosis \cite{2,3,4,5}.

\begin{figure}[t]
    \centering
    \begin{subfigure}[b]{0.48\textwidth}
        \centering
        \includegraphics[width=\textwidth]{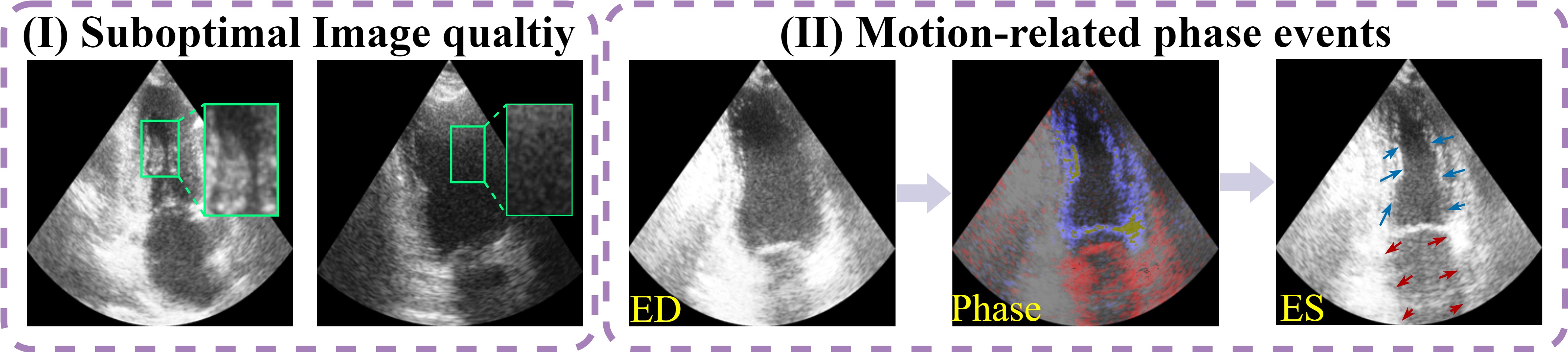}
        \caption{Segmentation challenges and phase-event motivation.}
        \label{fig:f1a}
    \end{subfigure}
    \hfill
    \begin{subfigure}[b]{0.48\textwidth}
        \centering
        \includegraphics[width=\textwidth]{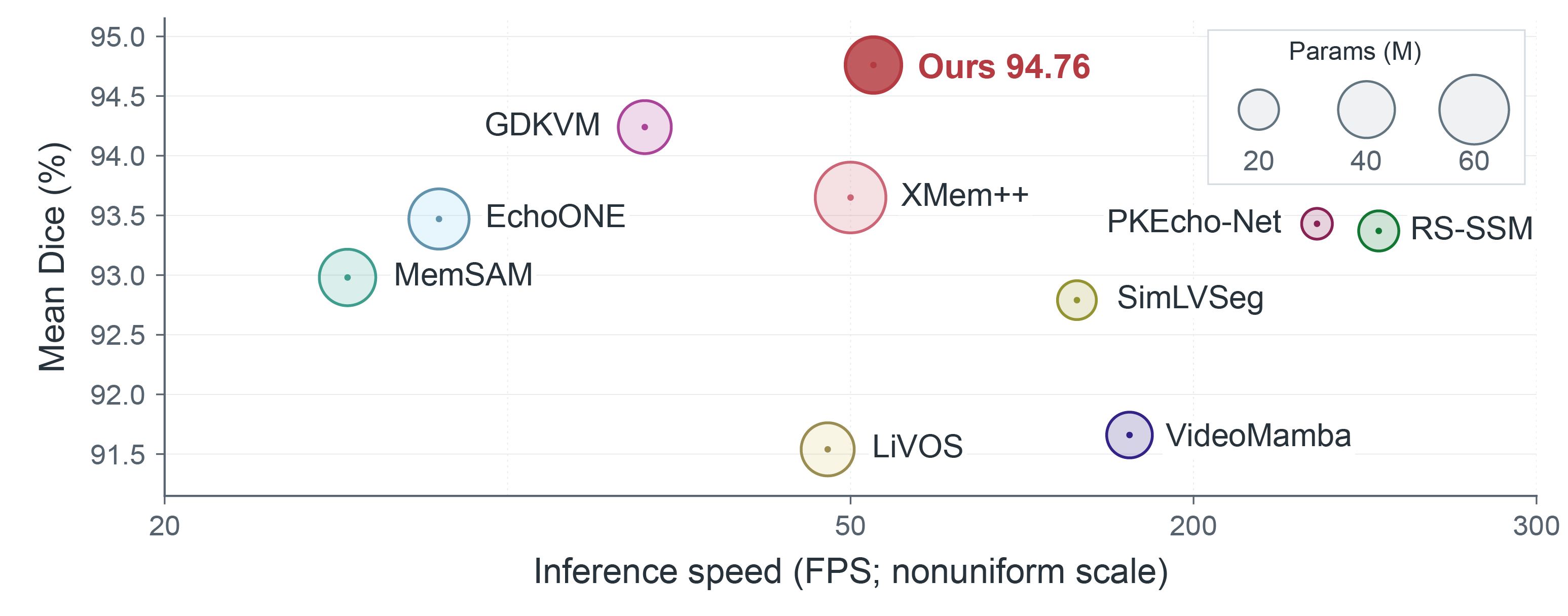}
        \caption{Accuracy--efficiency comparison.}
        \label{fig:f1b}
    \end{subfigure}
  \caption{Echocardiographic segmentation challenges. (I) Speckle noise and weak LV boundaries. (II) ED-to-ES deformation and the corresponding phase-event map.}
    \label{f1}
\end{figure}
However, echocardiographic video segmentation remains challenging under degraded visual evidence and non-rigid cardiac motion. Speckle noise and weak or missing LV boundaries obscure ventricular contours (Fig.~\ref{fig:f1a}(I)), while ED--ES deformation produces substantial changes in ventricular shape, scale, and boundary location (Fig.~\ref{fig:f1a}(II)). These challenges place competing demands on temporal modeling. Historical representations can provide anatomical context when current boundaries are ambiguous, but may become outdated as the ventricle deforms. Excessive reliance on history can hinder adaptation to anatomical changes, whereas indiscriminate incorporation of current observations may propagate imaging artifacts through memory. For memory-based segmentation, these competing demands motivate selective integration of current observations with historical representations to retain useful temporal context while adapting to anatomical changes.

Frame-wise models learn spatial representations for anatomical
segmentation~\cite{11201714}, while multi-frame and video-based
methods incorporate temporal context through feature aggregation
or spatiotemporal representation
learning~\cite{ahn2021multiframe,maani2024simlvseg}. Learnable
kernels further capture inter-frame
information~\cite{wu2023pkecho}. Motion-guided approaches
incorporate estimated motion into segmentation or jointly model
segmentation and tracking~\cite{wei2020clas,ta2020joint}.
Recurrent methods instead maintain historical representations
through memory updates. GDKVM employs gated delta updates
for key--value memory~\cite{gdkvm}, whereas OSA introduces
orthogonalized state updates and anatomical prior-aware feature
enhancement~\cite{wang2026osa}. In contrast, our work focuses
on event-conditioned memory writing, using adjacent-frame
feature variations to regulate spatial contributions before
key--value aggregation and the overall strength of recurrent
updates.

To this end, we propose CardioPEGM, which combines
deformation-sensitive representation learning with event-guided
recurrent memory for echocardiographic video segmentation.
ECTMAE pretrains a frame-wise 2D encoder through motion-aware
tube masking, masked reconstruction, and forward--reverse
temporal contrastive learning. ED--ES appearance differences
provide a prior for sampling regions potentially affected
by cardiac deformation, while temporal contrast encourages
representations sensitive to temporal variations. PEGM then
decomposes normalized adjacent-frame feature differences into
complementary positive and negative events, conditioned on the
preceding object prediction. The resulting spatial gate modulates
the contributions of current object-aware features before memory
writing, while its aggregate response regulates the input strength
of stabilized mLSTM matrix memory. Rather than explicitly
estimating tissue displacement, this mechanism leverages
feature-level temporal changes to guide the integration of
current observations with accumulated historical associations.
We evaluate CardioPEGM on CAMUS and EchoNet-Dynamic and
examine its accuracy--efficiency trade-off in Fig.~\ref{fig:f1b}.
Our contributions are threefold:

\begin{itemize}
    \item We introduce PEGM, an event-guided memory mechanism
    that uses object-conditioned inter-frame feature variations
    to jointly regulate spatial value contributions and
    recurrent input strength before matrix-memory updates.

    \item We develop ECTMAE, integrating motion-aware
tube masking, masked reconstruction, and forward--reverse
temporal contrast to pretrain a frame-wise 2D encoder
for event-guided recurrent segmentation.

    \item We evaluate CardioPEGM on CAMUS and EchoNet-Dynamic,
    achieving 94.76\% Dice and 2.94\,mm HD95 on CAMUS,
    and 93.48\% Dice and 2.77\,pixel HD95 on EchoNet-Dynamic.
\end{itemize}

\section{Related Work}

\subsection{Temporal Modeling for Echo Video Segmentation}
Temporal modeling for echocardiographic segmentation encompasses
feature aggregation, motion-guided learning, and memory-based propagation.
Multi-frame attention~\cite{ahn2021multiframe} and learnable
kernels~\cite{wu2023pkecho} integrate contextual information across
observations, while joint segmentation--tracking and motion-guided
approaches exploit inter-frame correspondence or motion
consistency~\cite{ta2020joint,wei2020clas,9946374,lin2024dsa}.
Memory-based video segmentation propagates object information through
stored representations~\cite{xmem}, providing an alternative to explicit
motion estimation. In echocardiography, GDKVM combines linear key--value
association with gated delta updates to summarize historical
information~\cite{gdkvm}. OSA further investigates the stability of
recurrent states through orthogonalized updates and anatomical
prior-aware feature enhancement~\cite{wang2026osa}.
These methods provide mechanisms for information retention, selective
updating, and state stabilization. PEGM also adopts recurrent memory,
but focuses on explicitly conditioning incoming writes on adjacent-frame
feature changes. It decomposes normalized feature variations into
positive and negative events and uses their spatial distribution and
aggregate response to modulate feature contributions and input gating,
respectively. Its distinction therefore lies in how temporal change
signals organize memory writing, rather than in the use of recurrent
memory or the absence of optical flow alone.

\subsection{Self-Supervised Pretraining for Ultrasound}
Self-supervised learning leverages unlabeled images and videos to
initialize representations for downstream ultrasound analysis.
Contrastive approaches construct and weight semantically consistent
sample pairs~\cite{chen2023metauscl}, while CMAE combines masked
reconstruction with contrastive learning to improve representation
transfer~\cite{CMAE}. Echocardiography-specific methods further exploit
the temporal structure of cardiac videos. SimLVSeg uses temporal
masking for self-supervised pretraining followed by weakly supervised
LV segmentation~\cite{maani2024simlvseg}. EchoFM combines
spatio-temporally consistent masking with periodic-driven contrastive
learning~\cite{kim2025echofm}, whereas EchoCardMAE introduces key-area
masking, temporal-invariant alignment across clips, and reconstruction
denoising~\cite{yang2026echocardmae}.

Beyond ultrasound, motion-aware masking has been explored in video
representation learning. MGM and MGMAE propagate masks using motion
vectors and optical flow, respectively~\cite{Fan_2023_ICCV,Huang_2023_ICCV}, while temporal
order learning exploits forward--reverse discrimination and shuffled
sequences~\cite{Wei_2018_CVPR,Dorkenwald_2022_CVPR}. Unlike motion-propagated masking,
ECTMAE uses ED--ES appearance changes as a coarse deformation prior
to guide spatial tube selection, keeping masked locations fixed
across frames. It combines motion-aware tube masking, masked
reconstruction, and forward--reverse temporal contrast to pretrain
a frame-wise 2D encoder, providing deformation-sensitive features
for event-guided PEGM memory writing.

\begin{figure*}
    \centering
    \includegraphics[width=\textwidth]{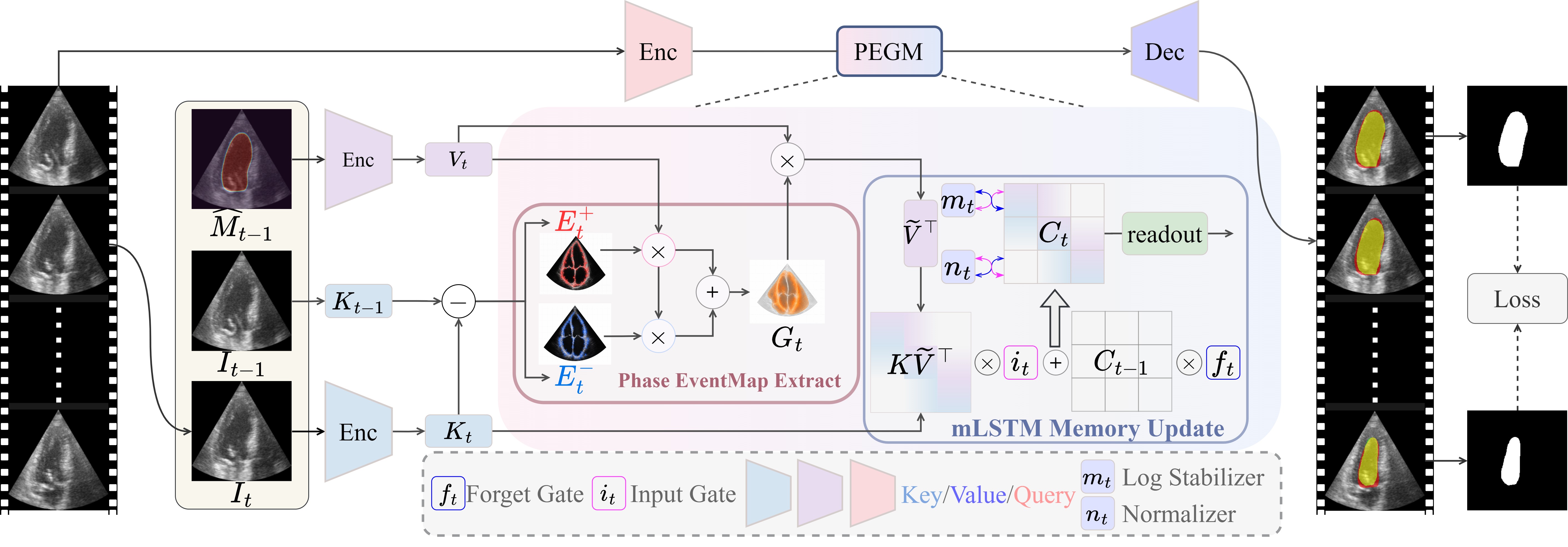}
    \caption{CardioPEGM uses object-conditioned changes in adjacent-frame features to guide spatial value weighting and recurrent input gating for LV segmentation.}
    \label{f2}
\end{figure*}
\section{Methods}

\subsection{Overview of CardioPEGM}
As illustrated in Fig.~\ref{f2}, CardioPEGM combines encoder pretraining with recurrent segmentation. Given an echocardiographic sequence $I_{1:T}\in\mathbb{R}^{T\times C_d\times H\times W}$, where $I_t\in\mathbb{R}^{C_d\times H\times W}$ denotes the $t$-th frame, the goal is to predict the corresponding LV masks $\{\widehat{M}_t\}_{t=1}^{T}$ throughout the sampled ED--ES interval. ECTMAE first pretrains a frame-wise 2D encoder through motion-aware tube masking, masked reconstruction, and forward--reverse temporal contrast. The pretrained encoder is subsequently used to extract frame-level features for recurrent segmentation.

Recurrent segmentation starts with image-driven initialization and uses memory to segment subsequent frames. An initialization head predicts the first-frame LV mask without ground-truth prompts. This estimate conditions value encoding and is written directly into memory, with the event branch bypassed. For each subsequent frame, the Key Encoder produces $K_t\in\mathbb{R}^{C_k\times P}$ for memory addressing, and the Value Encoder combines the current frame with the preceding prediction $\widehat{M}_{t-1}$ to produce object-aware features $V_t\in\mathbb{R}^{N\times C_v\times P}$, where $P$ and $N$ denote the numbers of spatial locations and target objects, respectively. The Value Encoder and event branch use the same preceding decoded soft probability map. PEGM extracts signed variations from normalized adjacent-frame keys to modulate spatial value contributions and recurrent input gating. The model queries the updated memory with $K_t$ and fuses the retrieved information with $V_t$ to predict $\widehat{M}_t$. The prediction and recurrent states propagate to the next frame.

\subsection{ECTMAE Pretraining Framework}
\begin{figure}
    \centering
    \includegraphics[width=0.68\textwidth]{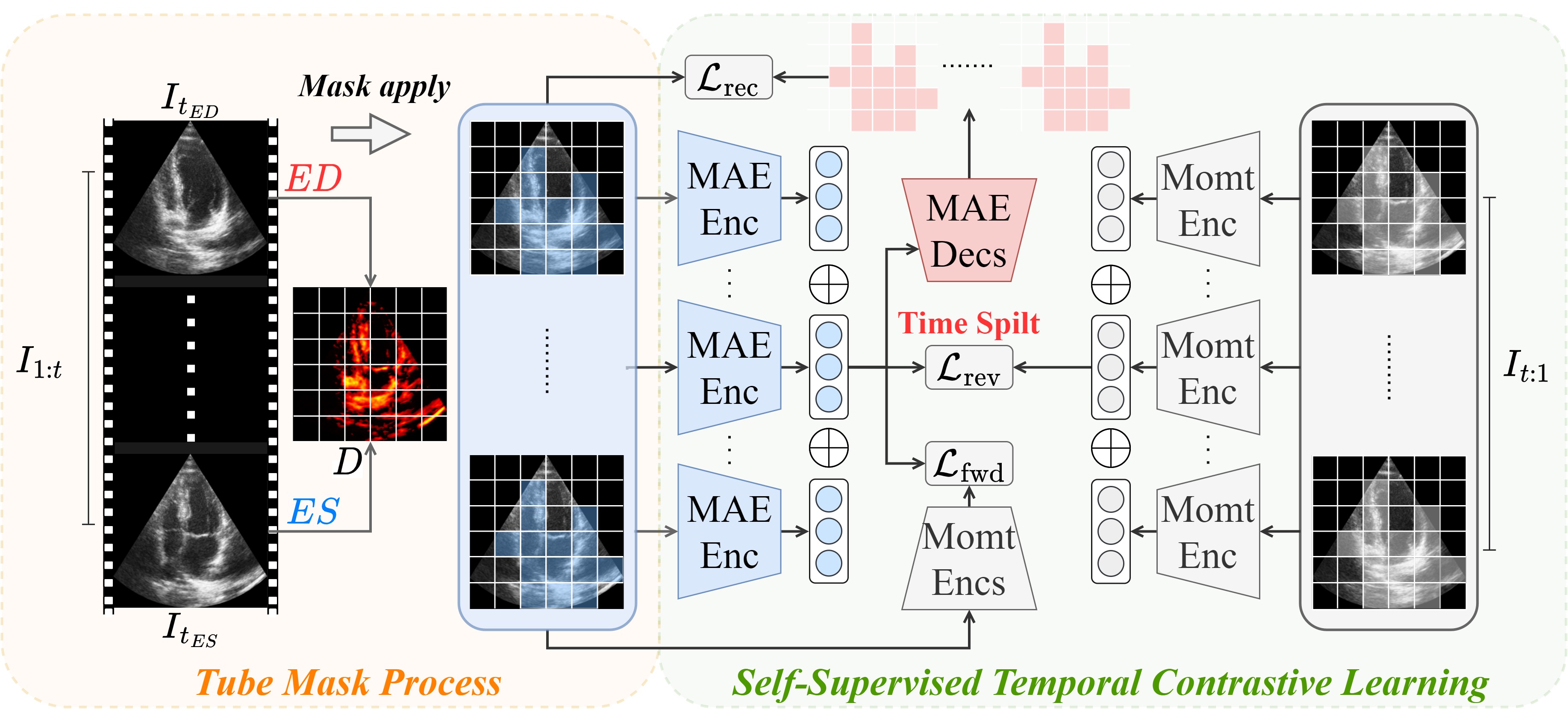}
    \caption{Overview of ECTMAE. Motion-aware tube masking targets deformation-sensitive regions, while masked reconstruction and forward--reverse contrastive learning provide sequence-level supervision during pretraining of the frame-wise 2D encoder.}
    \label{f3}
\end{figure}

Masked modeling has been adapted to echocardiographic videos through
spatiotemporal masking and domain-specific reconstruction
objectives~\cite{kim2025echofm,yang2026echocardmae}. As shown in
Fig.~\ref{f3}, ECTMAE combines motion-aware tube masking, masked
reconstruction, and forward--reverse temporal contrast to pretrain a
frame-wise 2D encoder. During pretraining, temporal fusion aggregates
frame representations for reconstruction and sequence-level
contrastive learning.

For ED--ES clips, we compute an appearance-change map from the two
endpoint frames:
$D=|I_{t_{\mathrm{ED}}}-I_{t_{\mathrm{ES}}}|\odot S$, where
$S\in\{0,1\}^{H\times W}$ denotes the valid ultrasound-sector mask.
The intensity contrast between the relatively dark ventricular cavity
and surrounding myocardium provides a coarse cue to regions affected
by boundary changes, although speckle variations may also contribute.
When phase indices are unavailable, $D$ is instead constructed by
aggregating adjacent-frame residuals,
$D=\sum_{t=1}^{T-1}w_t|I_{t+1}-I_t|\odot S$, where $w_t$ denotes
the normalized weight assigned to each frame transition.
Both strategies provide appearance-based sampling priors rather than
physical motion estimates. We divide $D$ into non-overlapping patches
and use their mean responses as sampling scores. A 75\% masking ratio
is applied over valid ultrasound-sector patches to encourage broad
coverage of candidate changing regions, while motion-weighted sampling
prioritizes patches with stronger appearance variations. The same
spatial mask $M$, where $M_p=1$ denotes a masked patch, is replicated
across all frames to construct a motion-aware tube mask.

For each masked frame $\widetilde I_t$, the online 2D encoder extracts
$Z_t=E_{\theta}(\widetilde I_t)\in\mathbb{R}^{C_z\times P}$, where $P$
denotes the number of patch tokens. Features from all frames are
concatenated along the token dimension and processed by a lightweight
temporal fusion module, yielding
$\bar Z_{1:T}=F_{\phi}(Z_{1:T})\in\mathbb{R}^{C_z\times TP}$.
A decoder reconstructs the masked patches from the fused features,
with supervision applied only to masked regions:
\begin{equation}
\mathcal{L}_{\mathrm{rec}}
=
\frac{
\sum_{t=1}^{T}\sum_{p}M_p
\left\|\hat I_{t,p}-I_{t,p}\right\|_2^2
}{
T\sum_{p}M_p
}.
\end{equation}
Keeping selected locations masked across the sequence discourages
direct temporal copying and encourages reconstruction from surrounding
anatomy and available temporal context.

To supplement reconstruction with temporal-order supervision, both branches fuse frame features using a residual \(3\times1\times1\) depthwise temporal convolution followed by a residual nonlinear feed-forward block. The convolution uses one step of zero padding at each end of the temporal axis. Reversing the input can change the features produced by the temporal fusion block, so the pooled embedding can remain sensitive to frame order. We apply spatiotemporal average pooling, projection, and \(\ell_2\) normalization to obtain \(q_i\in\mathbb{R}^{d}\) from the masked online clip and \(k_i^{+},k_i^{-}\in\mathbb{R}^{d}\) from the unmasked forward and time-reversed clips, respectively. The forward clip follows the sampled order from end-diastole (ED) to end-systole (ES), and the negative clip is formed by reversing the same frames along the time axis before target encoding. Following CMAE~\cite{CMAE}, we update the target parameters by exponential moving average, \(\xi\leftarrow\mu\xi+(1-\mu)\theta_o\), where \(\xi\) and \(\theta_o\) are the target and online parameters, respectively, and \(\mu\) is the momentum coefficient. The target branch receives no gradients. We use \(k_i^{+}\) as the positive and \(k_i^{-}\) as the sequence-specific negative:
\begin{equation}
\begin{aligned}
\mathcal{L}_{\mathrm{fwd}}
&=
-\frac{1}{B}\sum_{i=1}^{B}
\log
\frac{e^{q_i^{\top}k_i^{+}/\tau}}
{\sum_{j=1}^{B}e^{q_i^{\top}k_j^{+}/\tau}},\\
\mathcal{L}_{\mathrm{rev}}
&=
-\frac{1}{B}\sum_{i=1}^{B}
\log
\frac{e^{q_i^{\top}k_i^{+}/\tau}}
{e^{q_i^{\top}k_i^{+}/\tau}+e^{q_i^{\top}k_i^{-}/\tau}}.
\end{aligned}
\end{equation}
Here, $B$ is the batch size and $\tau>0$ is the temperature.
$\mathcal{L}_{\mathrm{fwd}}$ aligns matching online and forward-target
embeddings within the batch, whereas $\mathcal{L}_{\mathrm{rev}}$
encourages higher similarity to the forward target than to its
reversed counterpart. The complete pretraining objective is
\begin{equation}
\mathcal{L}
=
\mathcal{L}_{\mathrm{rec}}
+
\lambda_{\mathrm{fwd}}\mathcal{L}_{\mathrm{fwd}}
+
\lambda_{\mathrm{rev}}\mathcal{L}_{\mathrm{rev}}.
\end{equation}
After pretraining, only the online 2D encoder is retained to initialize
the frame encoder of CardioPEGM.

\subsection{Phase-Event Gated Memory}
PEGM aggregates frame-level object information through recurrent
key--value association. It maintains an associative matrix memory
$C_t\in\mathbb{R}^{N\times C_k\times C_v}$, together with a normalization
state $n_t\in\mathbb{R}^{N\times C_k\times1}$ and a logarithmic stabilizer
$m_t\in\mathbb{R}^{N\times1\times1}$. For fixed feature dimensions and
number of target objects, the recurrent state size is independent of
sequence length. The normalization state supports memory readout, while
the logarithmic stabilizer ensures stable recurrent gating. PEGM uses
phase-event responses to modulate the spatial contributions of current
object-aware features and regulate the input gate, integrating new
associations with accumulated historical information.

\paragraph{Phase-Event Extraction.}
We normalize the key representation along the channel dimension at
each spatial location and compute adjacent-frame differences as
$\bar K_t=K_t/(\|K_t\|_{2,c}+\epsilon)$ and
$\Delta K_t=\bar K_t-\bar K_{t-1}$ for $t\geq 2$.
The signed difference is decomposed into two nonnegative responses:
\begin{equation}
E_t^{+}=\max(0,\Delta K_t),
\qquad
E_t^{-}=-\min(0,\Delta K_t).
\end{equation}
Here, $E_t^{+}$ and $E_t^{-}$ capture increasing and decreasing
components of normalized feature variation, without assigning
them fixed anatomical or motion directions. We condition these
responses on the preceding segmentation prediction:
\begin{equation}
E_t=
\widehat M_{t-1}\odot E_t^{+}
+
(1-\widehat M_{t-1})\odot E_t^{-},
\end{equation}
The previous mask $\widehat M_{t-1}$ is resized and broadcast across channels to weight positive responses by foreground membership and negative responses by background membership. This assignment provides an object-conditioned cue for memory writing. The feature differences can reflect both anatomical changes and imaging artifacts.

For multiple objects, the feature differences are shared before
mask conditioning. We aggregate the conditioned events across
channels and combine them with the current normalized key:
\begin{equation}
G_t=
\sigma\!\left(
\phi_e\!\left[
\bar K_t\odot
\left(1+\sum\nolimits_c E_{t,c}\right)
\right]\right),
\end{equation}
where $\bar K_t$ is broadcast across objects and the aggregated
event response across key channels. Here, $\phi_e$ denotes an
MLP-style projection and $\sigma$ the sigmoid function. The
resulting $G_t\in\mathbb{R}^{N\times P}$ represents learned
spatial write importance rather than explicit tissue displacement.
Its spatial distribution modulates current value writing, while
its mean regulates the subsequent input gate.

\paragraph{Event-Guided Stabilized State Update.}
PEGM updates memory in two stages: an event-conditioned spatial gate
modulates current object features before key--value aggregation, while
stabilized mLSTM \cite{mlstm} gates balance new associations against
historical memory. Let $\bar G_t$ denote the spatial mean of $G_t$.
The event-modulated value and matrix-memory update are defined as
\begin{equation}
\begin{aligned}
\widetilde V_t(p)
&=
\left[1+G_t(p)-\bar G_t\right]V_t(p),\\
C_t
&=
f_tC_{t-1}
+
i_tK_t\widetilde V_t^{\top}.
\end{aligned}
\end{equation}

The mean-centered modulation maintains unit-mean spatial weights,
assigning larger weights to locations with higher gate responses. The association $K_t\widetilde V_t^{\top}$
integrates spatially weighted object information, while $f_t$
controls the retention of historical associations.

The key--value association is projected to obtain the forget and
input pre-activations
$\widetilde f_t,\widetilde i_t\in\mathbb{R}^{N\times1\times1}$.
Following the stabilized mLSTM update, the gates are computed as
\begin{equation}
\begin{aligned}
m_t
&=
\max\!\left(
\log\sigma(\widetilde f_t)+m_{t-1},
\widetilde i_t
\right),\\
f_t
&=
\exp\!\left(
\log\sigma(\widetilde f_t)+m_{t-1}-m_t
\right),\\
i_t
&=
\exp\!\left(
\widetilde i_t-m_t
\right)\bar G_t .
\end{aligned}
\end{equation}
Here, $m_t$ stabilizes the exponential gates, while $\bar G_t$
modulates the input strength. Thus, PEGM combines
spatially selective value writing with event-conditioned
recurrent gating, allowing feature-level variations to guide
where and how strongly current information contributes to memory.

\paragraph{Memory Retrieval and Recursive Prediction.}
Besides $C_t$, PEGM maintains a normalizer
$n_t\in\mathbb{R}^{N\times C_k\times1}$:
\begin{equation}
n_t=
f_tn_{t-1}
+i_t\,\mathrm{Mean}_{C_v}
\left(
\frac{K_t\widetilde V_t^{\top}}{\sqrt{C_v}}
\right),
\end{equation}
where $\mathrm{Mean}_{C_v}(\cdot)$ averages over the value-channel
dimension. The normalized readout
$R_t\in\mathbb{R}^{N\times C_v\times P}$ is obtained by
\begin{equation}
R_t=
\mathrm{LN}\left(
\frac{C_t^{\top}K_t}
{\max\left(
\left|n_t^{\top}K_t\right|,
e^{-m_t}
\right)+\epsilon}
\right),
\end{equation}
With zero initialization and shared update gates, the recurrences in Eqs. (7) and (9) give \(n_t=\operatorname{Mean}_{C_v}(C_t)/\sqrt{C_v}\), provided that the first-frame write follows the same scaling. Layer normalization is applied across value channels at each spatial location. Under the standard-deviation-plus-\(\epsilon_{\mathrm{LN}}\) convention, dividing by the positive scalar \(d_t\) in Eq. (10) is equivalent in exact arithmetic to scaling the normalization offset to \(d_t\epsilon_{\mathrm{LN}}\).
\begin{equation}
\widetilde R_t=R_t+\gamma\odot V_t,
\end{equation}
where $\gamma$ is a learnable channel-wise scale. Both value encoding
and event conditioning depend on the preceding prediction
$\widehat M_{t-1}$. The residual path retains direct access to
current-frame object features alongside the accumulated memory
readout, allowing the decoder to combine current evidence with
historical context. The fused representation is decoded into
$\widehat M_t$, and the prediction and states $(C_t,n_t,m_t)$
are propagated recursively, starting from the image-driven
first-frame initialization.

\section{Experiments}
\subsection{Implementation Details}

We use ConvNeXtV2-Tiny~\cite{Convnextv2} as the backbone for both ECTMAE pretraining and video segmentation. The recurrent states are stabilized using learnable channel-wise weighted normalization. All models are optimized with AdamW~\cite{adamw}, using an initial learning rate of $1\times10^{-4}$, a weight decay of $0.05$, and gradient centralization \cite{gc}. The segmentation loss combines Dice and pixel-wise cross-entropy losses~\cite{gdkvm,Livos}. In ECTMAE, the reconstruction, forward-contrastive, and temporal-reversal losses are weighted by $1$, $0.5$, and $0.1$, respectively.

CAMUS and EchoNet-Dynamic are independently split at the patient level into training, validation, and test sets at a ratio of $7{:}1{:}2$, with identical splits used for all compared methods. Data augmentation is applied only during training, and ECTMAE is pretrained exclusively on the training partition of each dataset to prevent information leakage. All experiments are conducted on two NVIDIA A800 GPUs with 160\,GB total memory.
\subsection{Datasets and Evaluation Metrics}
\paragraph{Datasets}
We evaluate the proposed method on two public echocardiography datasets, CAMUS~\cite{CAMUS} and EchoNet-Dynamic~\cite{Echodynamic}, under dense and sparse temporal supervision, respectively.

CAMUS contains A2C and A4C echocardiographic videos from 500 patients, with LVEF measurements and image-quality assessments. The publicly released dataset provides frame-wise segmentation masks throughout the cardiac cycle for the left ventricular cavity, myocardium, and left atrium. We use LV cavity masks from the ED--ES half-sequence, uniformly sampling 10 frames including both endpoints. Frames are resized to $256\times256$, yielding $10\times256\times256$ clips. All 10 frames are supervised using the provided masks.

EchoNet-Dynamic contains 10,030 A4C videos from distinct patients, with reference LVEF, EDV, and ESV values. Expert LV masks are available only at ED and ES. We uniformly sample 10 frames from the ED--ES interval, including both annotated endpoints, and resize them to $128\times128$, yielding $10\times128\times128$ clips. All frames are processed recurrently, while supervision is applied only at ED and ES.

\paragraph{Evaluation Metrics.}
We report Dice in percent and HD95 and ASSD in millimeters for CAMUS
and in pixels for EchoNet-Dynamic. Metrics are averaged over all
sampled ED--ES frames for CAMUS and over the annotated ED and ES
frames for EchoNet-Dynamic. LVEF is estimated from the predicted ED
and ES masks using the biplane Simpson method for CAMUS and the
corresponding single-view protocol for EchoNet-Dynamic. Reference
LVEF is computed from the ground-truth contours using the same
volume-estimation code to isolate contour-induced error. We report
Pearson correlation in percent and the mean and standard deviation
of the signed LVEF error in percentage points. Signed error is
defined as predicted minus reference LVEF.

\begin{table*}[t]
    \centering
    \caption{Quantitative comparison on CAMUS and EchoNet-Dynamic. Dice, HD95, and ASSD are reported as mean $\pm$ sample SD across test patients.}
    \label{tsota}
    \begingroup
    \small
    \setlength{\tabcolsep}{1.2pt}
    \renewcommand{\arraystretch}{1.12}
    \begin{tabular*}{\textwidth}{
        @{\extracolsep{\fill}}
        lccccccccccc
        @{}
    }
        \toprule
        \multirow{2}{*}{\textbf{Method}} &
        \multirow{2}{*}{\textbf{Venue}} &
        \multicolumn{5}{c}{\textbf{CAMUS}} &
        \multicolumn{5}{c}{\textbf{EchoNet-Dynamic}} \\
        \cmidrule(lr){3-7}
        \cmidrule(lr){8-12}
        & &
        \shortstack{Dice} &
        \shortstack{HD95} &
        \shortstack{ASSD} &
        \shortstack{Corr.} &
        \shortstack{Bias$\pm$SD} &
        \shortstack{Dice} &
        \shortstack{HD95} &
        \shortstack{ASSD} &
        \shortstack{Corr.} &
        \shortstack{Bias$\pm$SD} \\
        \midrule

        XMem++
        & ICCV'23
        & 93.65$_{\pm\text{\scriptsize 2.89}}$ & 3.24$_{\pm\text{\scriptsize 1.86}}$ & 1.37$_{\pm\text{\scriptsize 0.63}}$ & 78.86 & $6.14{\pm}\mathbf{5.32}$
        & 87.72$_{\pm\text{\scriptsize 3.92}}$ & 4.16$_{\pm\text{\scriptsize 1.86}}$ & 1.97$_{\pm\text{\scriptsize 1.07}}$ & 66.28 & $9.90{\pm}9.76$ \\

        VideoMamba
        & ECCV'24
        & 91.66$_{\pm\text{\scriptsize 2.54}}$ & 6.14$_{\pm\text{\scriptsize 1.68}}$ & 2.63$_{\pm\text{\scriptsize 0.75}}$ & 64.48 & $-6.21{\pm}12.84$
        & 90.31$_{\pm\text{\scriptsize 2.67}}$ & 5.01$_{\pm\text{\scriptsize 1.76}}$ & 1.98$_{\pm\text{\scriptsize 0.72}}$ & 70.09 & $\textbf{0.23}{\pm}10.64$ \\

        LiVOS
        & CVPR'25
        & 91.54$_{\pm\text{\scriptsize 3.46}}$ & 4.38$_{\pm\text{\scriptsize 2.01}}$ & 2.29$_{\pm\text{\scriptsize 0.97}}$ & 63.92 & $3.07{\pm}9.27$
        & 91.42$_{\pm\text{\scriptsize 3.24}}$ & 4.31$_{\pm\text{\scriptsize 2.14}}$ & 2.45$_{\pm\text{\scriptsize 0.96}}$ & 62.23 & $0.60{\pm}9.60$ \\

        RS-SSM
        & CVPR'26
        & 93.37$_{\pm\text{\scriptsize 1.89}}$ & 3.63$_{\pm\text{\scriptsize 1.32}}$ & 1.48$_{\pm\text{\scriptsize 0.56}}$ & 82.21 & $-1.88{\pm}6.80$
        & 92.33$_{\pm\text{\scriptsize 1.93}}$ & 3.14$_{\pm\text{\scriptsize 1.31}}$ & 1.33$_{\pm\text{\scriptsize 0.67}}$ & 76.85 & $-0.56{\pm}9.17$ \\

        PKEcho-Net
        & AAAI'23
        & 93.43$_{\pm\text{\scriptsize 2.77}}$ & 5.76$_{\pm\text{\scriptsize 1.85}}$ & 2.26$_{\pm\text{\scriptsize 0.89}}$ & 79.53 & $-8.26{\pm}7.41$
        & 92.17$_{\pm\text{\scriptsize 2.89}}$ & 3.94$_{\pm\text{\scriptsize 1.86}}$ & 1.78$_{\pm\text{\scriptsize 0.81}}$ & 78.21 & $-0.74{\pm}9.05$ \\

        MemSAM
        & CVPR'24
        & 92.98$_{\pm\text{\scriptsize 3.06}}$ & 3.93$_{\pm\text{\scriptsize 1.82}}$ & 1.56$_{\pm\text{\scriptsize 0.72}}$ & 73.01 & $-8.09{\pm}8.24$
        & 92.37$_{\pm\text{\scriptsize 3.37}}$ & 7.10$_{\pm\text{\scriptsize 2.75}}$ & 2.78$_{\pm\text{\scriptsize 0.87}}$ & 79.51 & $-1.28{\pm}9.07$ \\

        SimLVSeg
        & UMB'24
        & 92.79$_{\pm\text{\scriptsize 1.46}}$ & 4.46$_{\pm\text{\scriptsize 1.34}}$ & 1.64$_{\pm\text{\scriptsize 0.84}}$ & 71.27 & $-9.76{\pm}8.47$
        & 92.31$_{\pm\text{\scriptsize 1.83}}$ & 4.14$_{\pm\text{\scriptsize 1.43}}$ & 1.51$_{\pm\text{\scriptsize 0.78}}$ & 79.73 & $-0.85{\pm}8.33$ \\
        
        EchoONE
        & CVPR'25
        & 93.47$_{\pm\text{\scriptsize 1.98}}$ & 3.53$_{\pm\text{\scriptsize 1.27}}$ & 1.53$_{\pm\text{\scriptsize 0.88}}$ & 76.48 & $4.87{\pm}8.72$
        & 92.45$_{\pm\text{\scriptsize 2.04}}$ & 6.21$_{\pm\text{\scriptsize 1.28}}$ & 2.61$_{\pm\text{\scriptsize 0.62}}$ & 79.93 & $-0.66{\pm}8.51$ \\
        
        GDKVM
        & ICCV'25
        & 94.24$_{\pm\text{\scriptsize 2.16}}$ & 3.27$_{\pm\text{\scriptsize 1.14}}$ & 1.42$_{\pm\text{\scriptsize 0.56}}$ & 79.20 & $5.22{\pm}9.20$
        & 93.14$_{\pm\text{\scriptsize 2.36}}$ & 3.09$_{\pm\text{\scriptsize 1.07}}$ & 1.48$_{\pm\text{\scriptsize 0.47}}$ & 81.26 & $-3.87{\pm}6.54$ \\

        \midrule
        \textbf{Ours}
        & --
        & \textbf{94.76}$_{\pm\text{\scriptsize 2.05}}$
        & \textbf{2.94}$_{\pm\text{\scriptsize 1.08}}$
        & \textbf{1.24}$_{\pm\text{\scriptsize 0.43}}$
        & \textbf{83.30}
        & $\mathbf{-0.49}{\pm}6.48$
        & \textbf{93.48}$_{\pm\text{\scriptsize 2.17}}$
        & \textbf{2.77}$_{\pm\text{\scriptsize 1.02}}$
        & \textbf{1.27}$_{\pm\text{\scriptsize 0.46}}$
        & \textbf{82.57}
        & $-0.42{\pm}\mathbf{5.79}$ \\
        \bottomrule
    \end{tabular*}
    \endgroup
\end{table*}

\begin{figure*}
    \centering
    \includegraphics[width=0.94\textwidth]{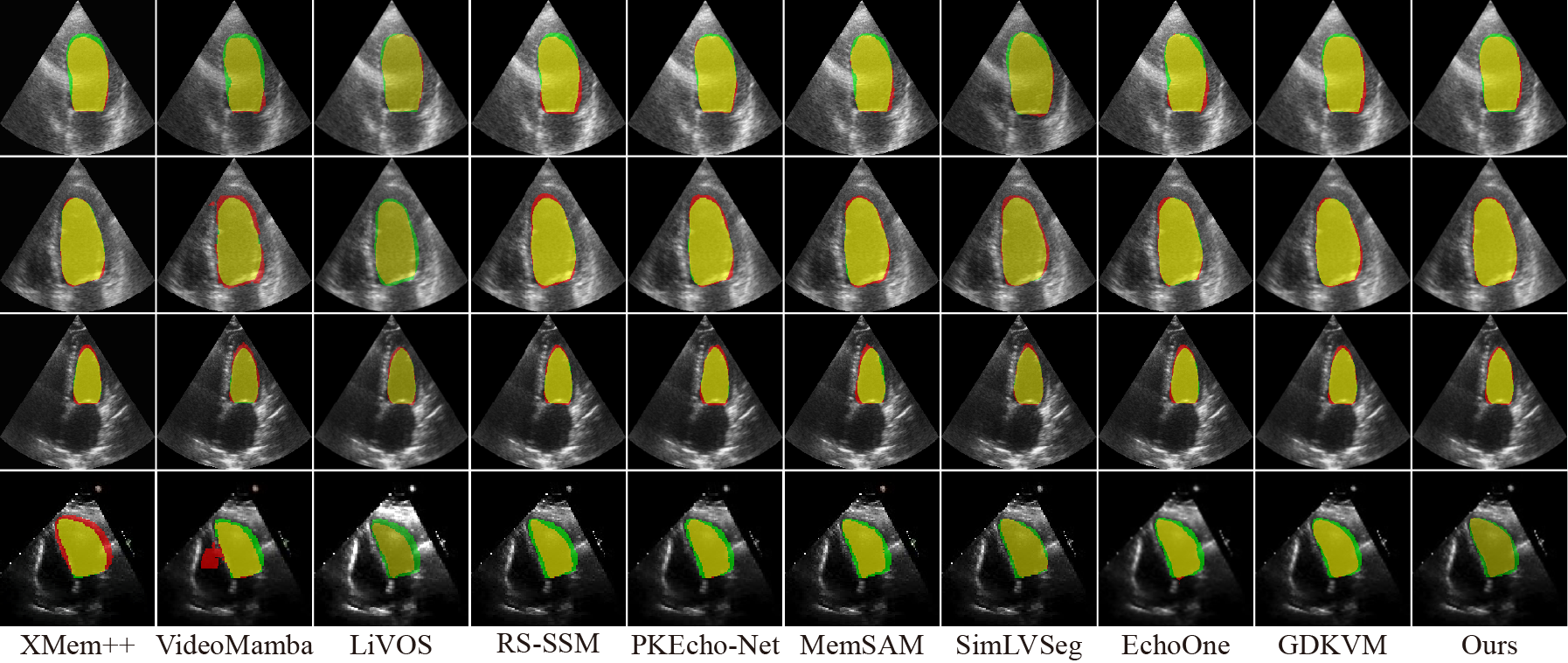}
   \caption{Qualitative comparison on CAMUS and EchoNet-Dynamic. Green denotes the ground-truth mask, red denotes the predicted mask, and yellow indicates their overlap.}
    \label{fig:placeholder}
\end{figure*}

\subsection{Comparison with State-of-the-art Methods}

We compare CardioPEGM with XMem++~\cite{xmem}, VideoMamba~\cite{videomamba},
LiVOS~\cite{Livos}, RS-SSM~\cite{zhu2026rs}, PKEcho-Net~\cite{wu2023pkecho},
MemSAM~\cite{Memsam}, SimLVSeg~\cite{maani2024simlvseg}, EchoONE~\cite{Echoone}, 
and GDKVM~\cite{gdkvm}, the closest key--value memory baseline.
Available baselines are retrained on the same patient-wise splits
and evaluated using the protocol above. XMem++ is the only baseline
initialized with ground-truth masks. All other baselines follow
CardioPEGM's image-based initialization protocol. For XMem++, we
propagate from both ground-truth ED and ES masks, score each endpoint
using the prediction from the opposite endpoint, and average the two
predictions at intermediate CAMUS frames.

CardioPEGM leads on Dice, HD95, ASSD, and LVEF correlation on both
datasets (Table~\ref{tsota}). With 39\,M parameters, CardioPEGM achieves real-time segmentation at 60~FPS on $256\times256$ CAMUS frames, with first-frame processing included in the timing for all methods.
We use paired patient-level bootstrap, keeping each CAMUS patient's
views and frames together. Relative to GDKVM, the paired Dice and
HD95 differences [95\% CIs] are
$+0.52\,[0.33,0.71]\,\mathrm{\%}$ and
$-0.33\,[-0.45,-0.22]\,\mathrm{mm}$ on CAMUS, and
$+0.34\,[0.20,0.49]\,\mathrm{\%}$ and
$-0.32\,[-0.43,-0.23]\,\mathrm{px}$ on EchoNet-Dynamic.
All four confidence intervals exclude zero, indicating consistent
improvements over GDKVM in Dice and HD95 across both datasets.

\begin{table*}[t]
    \centering
    \begin{minipage}[t]{0.312\textwidth}
        \centering
        \small
        \caption{Overall component ablation on CAMUS.}
        \label{tab:ablation_overall}
        \setlength{\tabcolsep}{2pt}
        \renewcommand{\arraystretch}{1.02}
        \begin{tabular}{@{}lccc@{}}
            \toprule
            Method & Dice & ASSD & HD95 \\
            \midrule
            LKVA baseline       & 93.60 & 2.25 & 3.96 \\
            ECTMAE+LKVA         & 93.87 & 1.98 & 3.71 \\
            PEGM                & 94.32 & 1.32 & 3.32 \\
            \textbf{CardioPEGM} & \textbf{94.76} & \textbf{1.24} & \textbf{2.94} \\
            \bottomrule
        \end{tabular}
    \end{minipage}\hfill
    \begin{minipage}[t]{0.305\textwidth}
        \centering
        \small
        \caption{Ablation of PEGM variants on CAMUS.}
        \label{tab:ablation_pegm}
        \setlength{\tabcolsep}{2pt}
        \renewcommand{\arraystretch}{1.02}
        \begin{tabular}{@{}lccc@{}}
            \toprule
            Variant & Dice & ASSD & HD95 \\
            \midrule
            w/o phase events       & 93.98 & 2.02 & 4.01 \\
            neutral events        & 94.11 & 1.74 & 3.72 \\
            swapped polarity      & 93.72 & 2.06 & 3.86 \\
            spatial only          & 94.23 & 1.59 & 3.45 \\
            gate only             & 94.16 & 1.63 & 3.47 \\
            sLSTM memory          & 94.51 & 1.38 & 3.13 \\
            w/o history           & 94.25 & 1.58 & 3.44 \\
            \textbf{full PEGM}    & \textbf{94.76} & \textbf{1.24} & \textbf{2.94} \\
            \bottomrule
        \end{tabular}
    \end{minipage}\hfill
    \begin{minipage}[t]{0.343\textwidth}
        \centering
        \small
        \caption{Comparison and ablation of ECTMAE pretraining on CAMUS.}
        \label{tab:ECTMAE_ablation}
        \setlength{\tabcolsep}{2pt}
        \renewcommand{\arraystretch}{1.02}
        \begin{tabular}{@{}lccc@{}}
            \toprule
            Method & Dice & ASSD & HD95 \\
            \midrule
            VideoMAE-style          & 94.25 & 1.75 & 3.56 \\
            EchoCardMAE            & 94.36 & 1.56 & 3.29 \\
            \midrule
            w/ uniform tube mask   & 94.21 & 1.66 & 3.67 \\
            w/o reversal contrast  & 94.32 & 1.61 & 3.41 \\
            Interior pairs    & 94.53 & 1.49 & 3.27 \\
            w/o reconstruction     & 94.47 & 1.52 & 3.24 \\
            \textbf{ECTMAE}        & \textbf{94.76} & \textbf{1.24} & \textbf{2.94} \\
            \bottomrule
        \end{tabular}
    \end{minipage}
\end{table*}

\subsection{Ablation Study}
\paragraph{Overall component ablation.}
We evaluate ECTMAE pretraining and PEGM memory through four
configurations under the same segmentation framework. The LKVA
baseline uses linear key--value associative memory without ECTMAE.
ECTMAE+LKVA adds pretraining while retaining LKVA, whereas PEGM
replaces LKVA with event-guided memory without pretraining.
CardioPEGM combines both components under fixed data splits and
downstream training protocols.

As shown in Table~\ref{tab:ablation_overall}, replacing LKVA with
PEGM improves Dice from 93.60\% to 94.32\% without ECTMAE and
from 93.87\% to 94.76\% with ECTMAE, demonstrating gains under
both pretraining conditions. Relative to LKVA,
ECTMAE alone reduces ASSD to 1.98, while PEGM alone reduces
it to 1.32. CardioPEGM achieves the best results across all
three metrics, with 94.76\% Dice, 1.24 ASSD, and 2.94 HD95.

\paragraph{PEGM variant ablation.}
We evaluate seven PEGM variants to examine event formulation,
writing pathways, and memory structure. \textit{w/o phase events}
removes event inputs while retaining feature-based spatial weighting
and input-gate scaling. \textit{Neutral events} sets $M=0.5$ only in
the event branch of Eq.~(5), yielding $\tfrac{1}{2}|\Delta K_c|$ per
channel while retaining the previous predicted mask in the value encoder.
\textit{Swapped polarity} reverses the foreground and background
assignments of the positive and negative events.
\textit{Spatial only} retains spatial value weighting in Eq.~(7)
and removes the explicit $\bar G_t$ multiplier in Eq.~(8).
\textit{Gate only} sets $\tilde V_t=V_t$ throughout the recurrence
and retains the $\bar G_t$ multiplier. Both variants use the same gate
pre-activation functions as full PEGM. \textit{sLSTM memory} replaces
the matrix state with a vector state while preserving event conditioning.
\textit{w/o history} resets recurrent states at each frame while retaining features and predictions used for event extraction and writing.

In Table~\ref{tab:ablation_pegm}, full PEGM achieves the best results
across all three metrics. Its gains over the no-event, neutral-event,
and swapped-polarity variants support the chosen mask-conditioned
polarity assignment under the evaluated ED--ES protocol. The gains over
the two write-path variants support combining spatial value weighting
with explicit input-gate scaling. Replacing the matrix state with an
sLSTM-style vector state reduces performance.

\paragraph{Comparison and ablation of ECTMAE.}
We compare ECTMAE with EchoCardMAE~\cite{yang2026echocardmae} and VideoMAE-style pretraining~\cite{videomae} using the same downstream PEGM architecture. We compare motion-aware and uniform tube masking at a 75\% masking ratio and separately remove \(\mathcal{L}_{\mathrm{rev}}\) and \(\mathcal{L}_{\mathrm{rec}}\). In the interior-frame variant, we form forward--reverse pairs using only the frames between ED and ES, while retaining ED and ES for mask construction and reconstruction.

On CAMUS, removing reversal contrast reduced downstream Dice from 94.76\% to 94.32\%. Using interior-frame reversal pairs yielded 94.53\% Dice. This variant excludes the original ED and ES frames from the reversal pairs and shortens the contrastive clips. The remaining frames still come from the phase-defined ED--ES interval, and reversing the shortened clips exchanges their new first and last frames. The relative contributions of interior frame order and clip-boundary cues therefore remain unresolved.

\begin{figure}[!htbp]
    \centering
    \begin{minipage}[b]{0.54\textwidth}
        \centering
        \begin{subfigure}[b]{0.49\linewidth}
            \centering
            \includegraphics[width=\linewidth]{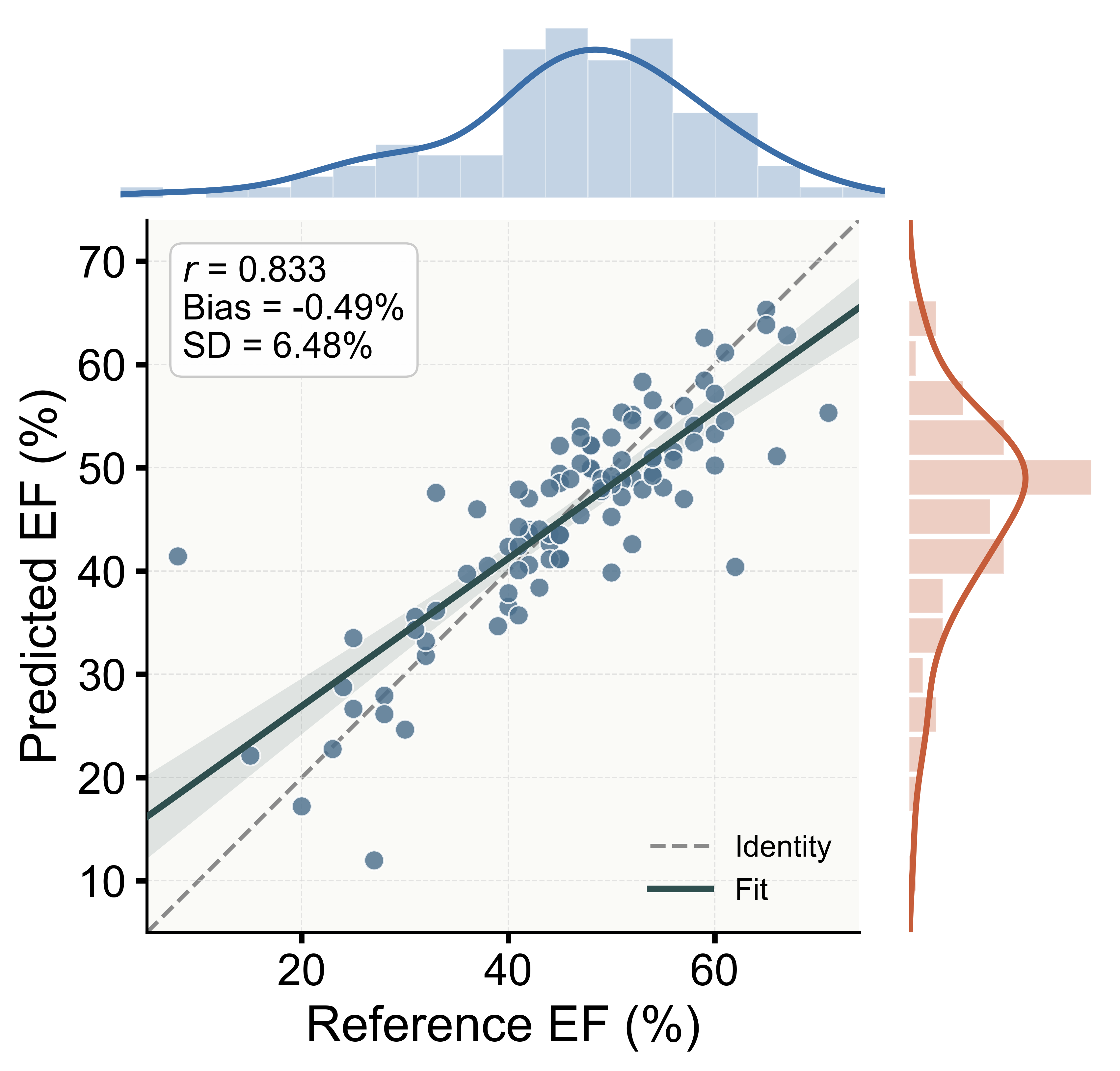}
            \caption{Linear regression}
            \label{fig:sub1}
        \end{subfigure}
        \hfill
        \begin{subfigure}[b]{0.49\linewidth}
            \centering
            \includegraphics[width=\linewidth]{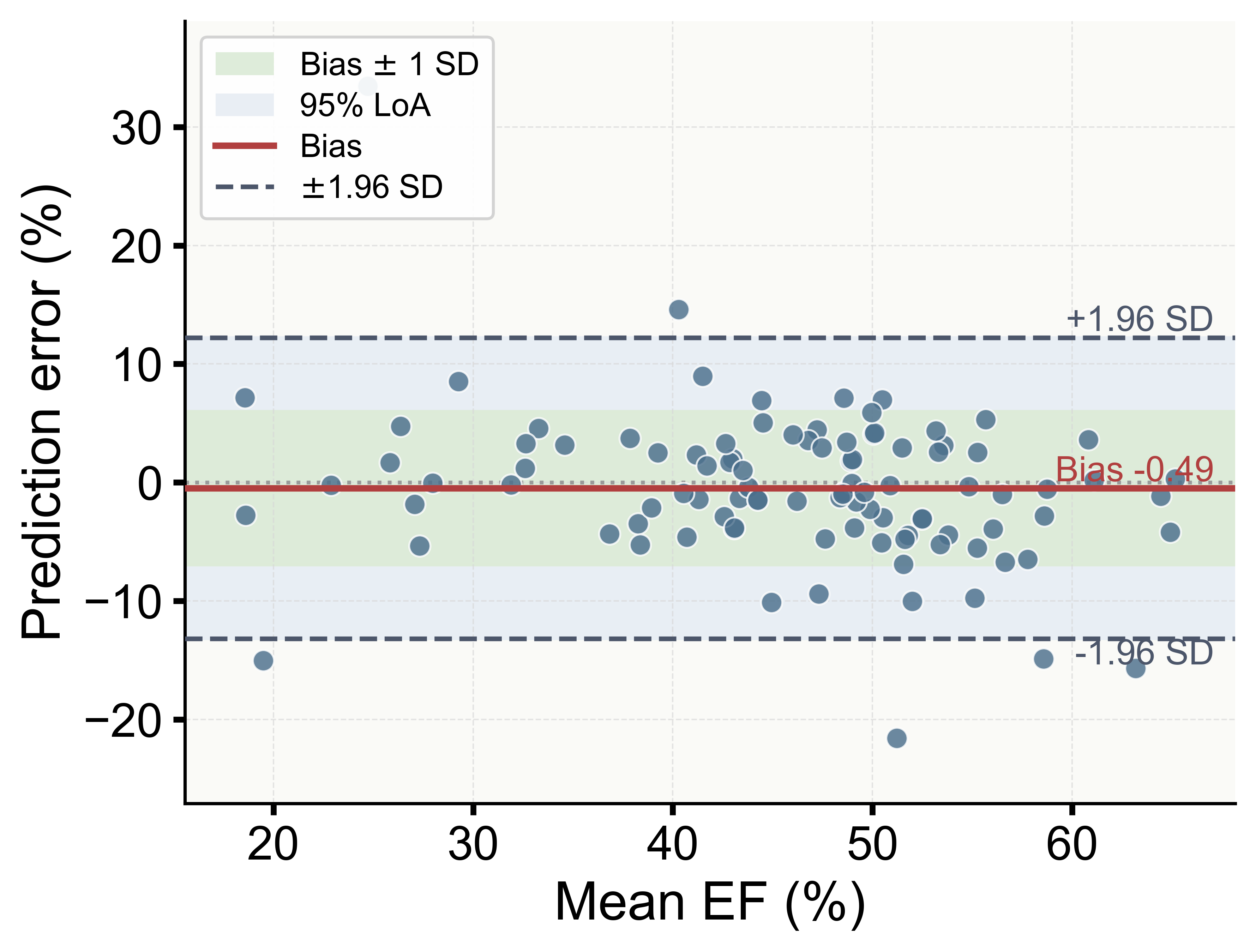}
            \caption{Bland--Altman analysis}
            \label{fig:sub2}
        \end{subfigure}
        \caption{Clinical consistency of segmentation-derived
        LVEF estimation.}
        \label{fig:lvef}
    \end{minipage}
    \hfill
    \begin{minipage}[b]{0.44\textwidth}
        \centering
        \includegraphics[width=\linewidth]{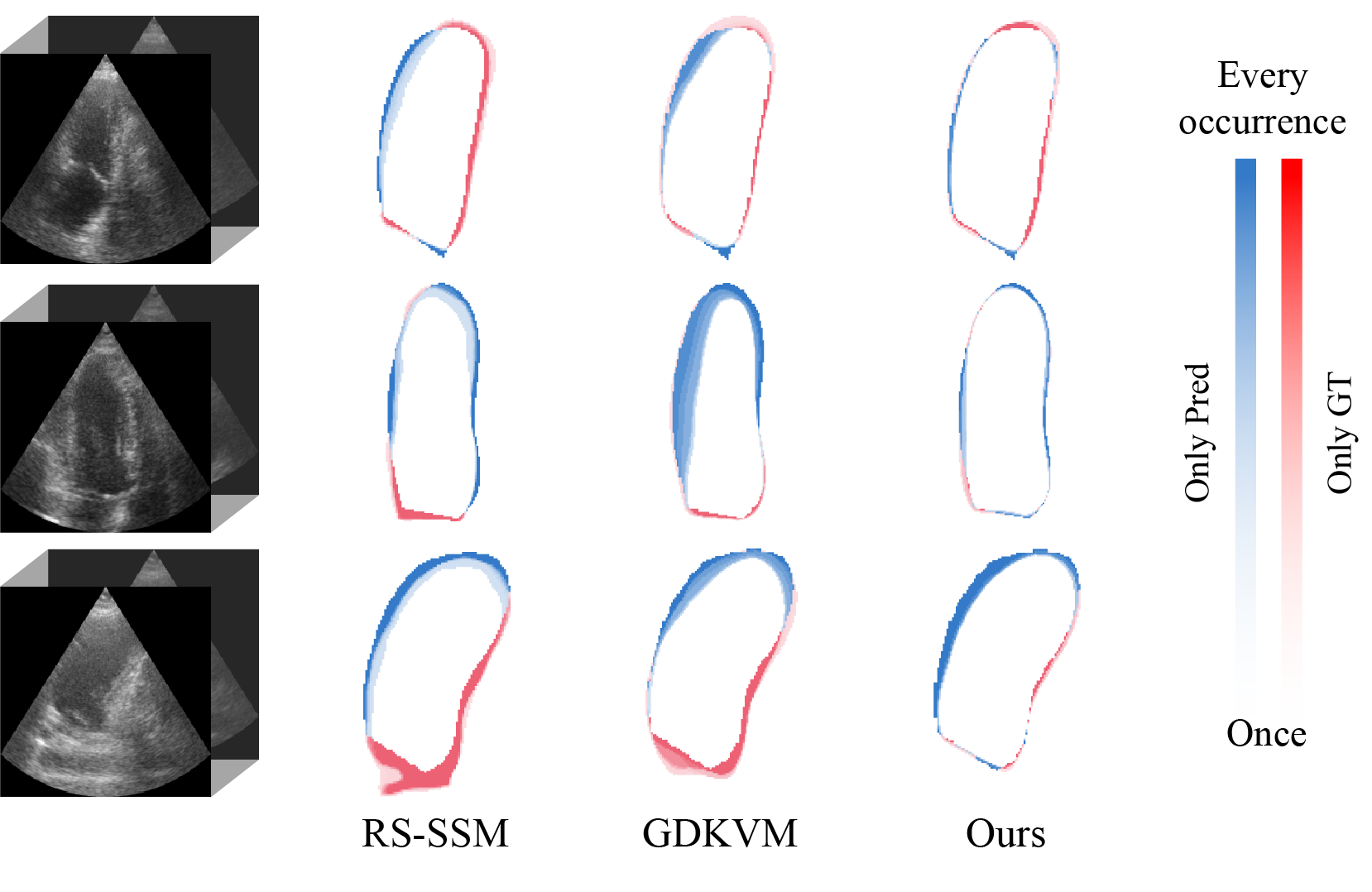}
        \caption{Segmentation contours across five round trips.}
        \label{fig:continuous}
    \end{minipage}
\end{figure}
\paragraph{Clinical consistency of LVEF estimation.}

As shown in Fig.~\ref{fig:lvef}, we estimate LVEF from predicted masks at known ED and ES frames.
Compared with LVEF derived from reference contours, predictions
achieve $r=0.83$ and an MAE of 4.41 percentage points. Bland--Altman analysis shows a mean bias
of $-0.49$ percentage points and 95\% limits of agreement from
$-13.19$ to $12.21$ percentage points. These results indicate
close agreement on average, with appreciable variation across
individual patients.

\begin{table}[!htbp]
\centering
\small
\setlength{\tabcolsep}{4pt}
\caption{Segmentation accuracy and same-frame degradation on CAMUS
over five ED--ES--ED round trips.}
\label{tab:repeated_playback}
\begin{tabular}{@{}lcccc@{}}
\toprule
Method &
\shortstack{Dice} &
\shortstack{HD95} &
\shortstack{Dice drop} &
\shortstack{HD95 rise} \\
\midrule
RS-SSM    & 92.34          & 5.68          & 1.43 & 1.62 \\
GDKVM     & 91.89          & 7.86          & 2.40 & 2.22 \\
CardioPEGM & \textbf{93.17} & \textbf{4.93} & \textbf{0.56} & \textbf{1.06} \\
\bottomrule
\end{tabular}
\end{table}

\paragraph{Repeated Playback Evaluation.}
Using the main-experiment checkpoints, all methods replay identical
CAMUS ED--ES--ED clips with one initialization and no memory resets.
Each visit to an annotated frame uses the same reference mask.
Dice drop (first minus later) and HD95 rise (later minus first)
are positive for degradation. We average these differences over
later visits, then over frames and views within each patient,
and finally across patients. Figure~\ref{fig:continuous} shows
narrower contour disagreement bands for CardioPEGM in the examples.
Table~\ref{tab:repeated_playback} reports accuracy retention for all
methods, with CardioPEGM achieving the highest overall Dice and
lowest HD95.

\subsection{Robustness, Transferability, and Limitations}

\begin{figure}[!htbp]
    \centering
    \includegraphics[width=0.5\textwidth]{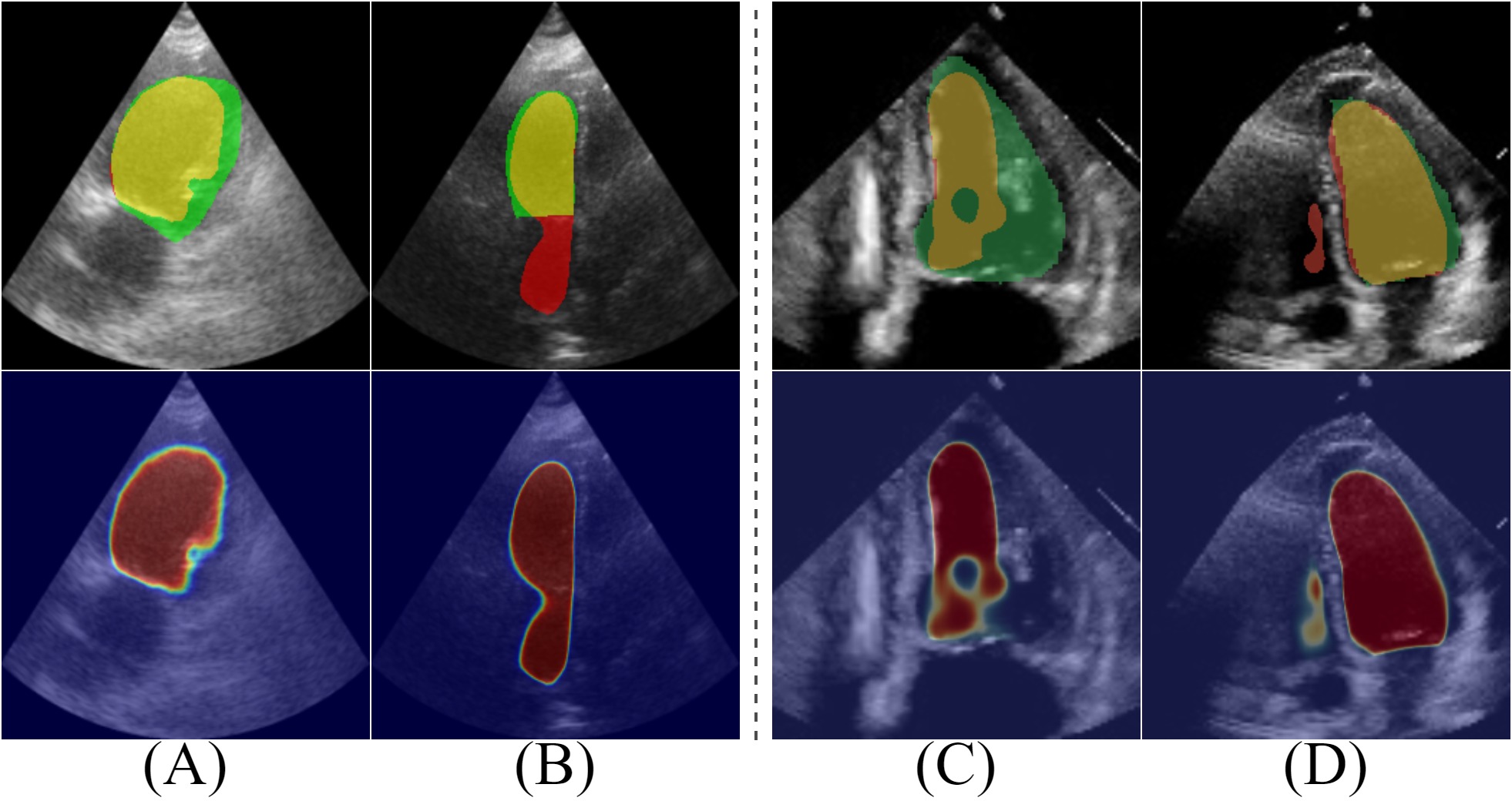}
    \caption{Robustness and cross-dataset transfer results.
    (A--B) Challenging CAMUS cases with degraded boundaries.
    (C--D) Zero-shot predictions on EchoNet-Dynamic.}
    \label{f6}
\end{figure}

In Fig.~\ref{f6}(A--B), CardioPEGM maintains coherent LV
localization under speckle noise, weak contrast, and partial boundary
dropout. Trained solely on medium-quality CAMUS videos, it achieves
89.08\% Dice on EchoNet-Dynamic without fine-tuning, surpassing
GDKVM (87.78\%) and RS-SSM (87.09\%) and showing cross-dataset
transfer.
However, generalization across acquisition domains and clinical
conditions remains unverified. Evaluation relies on known ED--ES
indices, and preliminary multi-cycle propagation uses repeated
sequences, requiring validation on naturally continuous recordings.
Robustness across image-quality groups, clinical LVEF thresholds,
and multi-center data remains unexplored. Phase events
capture learned feature variations rather than explicit tissue
motion. Future work will address automatic phase localization,
natural multi-cycle evaluation, quality-stratified analysis,
and broader clinical validation.

\section{Conclusion}
We presented CardioPEGM, a unified framework for echocardiography video segmentation that combines motion-sensitive self-supervised pretraining with recurrent cardiac memory modeling. ECTMAE improves the frame encoder through motion-aware tube masking and forward--reverse contrastive learning, while PEGM uses phase events to regulate spatially selective writing into stabilized matrix memory. Experiments on CAMUS and EchoNet-Dynamic demonstrate improved segmentation accuracy, LVEF estimation, and cross-dataset generalization under both dense and sparse temporal supervision. Future work will investigate automatic cardiac-phase discovery and broader multi-center validation.



\bibliographystyle{unsrt}
\bibliography{main}


\providecolor{Apricot}{cmyk}{0,0.32,0.52,0}
\providecolor{verifyblue}{RGB}{20,80,170}
\providecommand{\verify}[1]{\textcolor{verifyblue}{\textbf{VERIFY: #1}}}
\providecommand{\method}{CardioPEGM}
\providecommand{\ectmae}{ECTMAE}
\providecommand{\pegm}{PEGM}
\providecommand{\R}{\mathbb{R}}
\providecommand{\placeholder}[2]{%
  \fbox{\parbox[c][#2][c]{0.96\linewidth}{\centering\small #1}}}

\clearpage
\onecolumn
\setcounter{page}{1}
\setcounter{section}{0}
\setcounter{subsection}{0}
\setcounter{subsubsection}{0}
\setcounter{equation}{0}
\setcounter{table}{0}
\setcounter{figure}{0}
\setcounter{algorithm}{0}
\renewcommand{\thesection}{S\arabic{section}}
\renewcommand{\theequation}{S\arabic{equation}}
\renewcommand{\thetable}{S\arabic{table}}
\renewcommand{\thefigure}{S\arabic{figure}}
\renewcommand{\thealgorithm}{S\arabic{algorithm}}
\ifdefined\theHsection
  \renewcommand{\theHsection}{supp.\arabic{section}}
\fi
\ifdefined\theHsubsection
  \renewcommand{\theHsubsection}{supp.\arabic{section}.\arabic{subsection}}
\fi
\ifdefined\theHsubsubsection
  \renewcommand{\theHsubsubsection}{supp.\arabic{section}.\arabic{subsection}.\arabic{subsubsection}}
\fi
\ifdefined\theHequation
  \renewcommand{\theHequation}{supp.\arabic{equation}}
\fi
\ifdefined\theHtable
  \renewcommand{\theHtable}{supp.\arabic{table}}
\fi
\ifdefined\theHfigure
  \renewcommand{\theHfigure}{supp.\arabic{figure}}
\fi
\ifdefined\theHalgorithm
  \renewcommand{\theHalgorithm}{supp.\arabic{algorithm}}
\fi
\ifdefined\hypersetup
  \hypersetup{pageanchor=false}
\fi
\maketitlesupplementary
\raggedbottom

\captionsetup{font=small,labelfont=bf}
\setlist[itemize]{leftmargin=1.4em,itemsep=1pt,topsep=2pt}
\setlist[enumerate]{leftmargin=1.5em,itemsep=1pt,topsep=2pt}
\setlength{\parindent}{1em}
\setlength{\parskip}{0pt}
\lstset{
  basicstyle=\ttfamily\footnotesize,
  frame=single,
  breaklines=true,
  columns=fullflexible,
  showstringspaces=false
}

\section{Scope of the Supplement}

This supplement provides implementation and reproducibility details
omitted from the main manuscript, covering data construction,
supervision, optimization, \ectmae{} pretraining, \pegm{}
implementation, evaluation, and visualization protocols.

\section{Data Preparation}

\paragraph{Datasets and splits.}
Table~\ref{tab:data_protocol} summarizes the dataset protocol.
Both CAMUS and EchoNet-Dynamic are split at the patient level, 
with identical splits across all comparisons and ablations. 
Data augmentation is restricted to training, while validation 
and test clips undergo deterministic resizing and normalization. For CAMUS, ten frames are sampled 
from each ED--ES interval, including both endpoints, with all 
frames used for supervision and evaluation. Physical pixel 
spacing is retained for boundary-distance evaluation and biplane 
LVEF estimation. For EchoNet-Dynamic, ten frames are sampled 
between the annotated endpoints (inclusive). Only endpoint 
frames are directly supervised and evaluated, while gradients 
propagate through the entire recurrent sequence.

\begin{table}[htbp]
\centering
\caption{Dataset construction and supervision protocol.}
\label{tab:data_protocol}
\small
\setlength{\tabcolsep}{4pt}
\begin{tabularx}{\linewidth}{lXX}
\toprule
Setting & CAMUS & EchoNet-Dynamic \\
\midrule
Views & A2C and A4C & A4C \\
Patients & 500 & 10,030 \\
Split & Patient-wise 7:1:2 & Patient-wise 7:1:2 \\
Frames per clip & 10, including ED and ES & 10, including both annotated endpoints \\
Input size & $256\times256$ & $128\times128$ \\
Supervision & Dense masks for all sampled frames in the ED--ES interval & Direct mask supervision at ED and ES only \\
Recurrent propagation & All 10 frames & All 10 frames \\
Segmentation metrics & Averaged over all 10 sampled frames & Computed at ED and ES only \\
Target & LV cavity & LV cavity \\
\bottomrule
\end{tabularx}
\end{table}
\begin{table}
\centering
\caption{Optimization settings used for downstream segmentation.}
\label{tab:seg_hyper}
\small
\setlength{\tabcolsep}{4.5pt}
\begin{tabular}{ll}
\toprule
Hyperparameter & Setting \\
\midrule
Backbone & ConvNeXtV2-Tiny \\
Optimizer & AdamW \\
Initial learning rate & $1\times10^{-4}$ \\
Minimum learning rate & $1\times10^{-6}$ \\
Weight decay & 0.05 \\
Schedule & Linear warm-up followed by cosine decay \\
Warm-up & 5 epochs \\
Training length & 60 epochs \\
Gradient centralization & Enabled before the optimizer step \\
Gradient clipping & Global norm 1.0 \\
Mixed precision & FP16 automatic mixed precision \\
Random seed & 3407 \\
Hardware & 2$\times$ NVIDIA A800 GPUs \\
Per-GPU batch size & 32 \\
Number of workers & 8 per process \\
Model selection & Highest validation Dice \\
\bottomrule
\end{tabular}
\end{table}
\paragraph{Preprocessing and augmentation.}

Each frame is resized to the target resolution, and pixel intensities are
scaled to $[0,1]$ by division by 255. During training, rotation, isotropic
scaling, and horizontal flipping are independently applied with a probability
of 0.5. The rotation angle and scaling factor are uniformly sampled from
$[-10^\circ,10^\circ]$ and $[0.8,1.2]$, respectively. The same transformation
is applied to all frames and masks within each sequence to preserve temporal
consistency. Bilinear interpolation is used for images and nearest-neighbor
interpolation for segmentation masks. No additional intensity perturbation is
applied.

\section{Implementation and Optimization Details}
\label{sec:supp_training_details}
We use ConvNeXtV2-Tiny as the image backbone for both \ectmae{} pretraining and recurrent segmentation, as shown in the Table \ref{tab:seg_hyper}. The value encoder additionally receives the previous predicted mask, while the image-driven initialization head predicts the first-frame mask without consuming a manual prompt. The recurrent state contains the associative matrix memory $C_t$, the key-wise normalizer $n_t$, and the log-domain stabilizer $m_t$.

The full-resolution prediction, auxiliary outputs, and image-driven
initialization head are supervised using the same segmentation loss:
\begin{equation}
\mathcal{L}_{\mathrm{seg}}
=
0.5\,\mathcal{L}_{\mathrm{Dice}}
+
0.5\,\mathcal{L}_{\mathrm{CE}}.
\end{equation}
No test-time augmentation is used.

\section{ECTMAE Pretraining Details}

\ectmae{} transfers video-level cardiac deformation into a frame-wise 2D
encoder. Given an ED--ES clip, the deformation proxy is computed as
\begin{equation}
D=
\left|
I_{t_{\mathrm{ED}}}-I_{t_{\mathrm{ES}}}
\right|\odot S,
\end{equation}
where $S$ denotes the valid ultrasound-sector mask. The deformation map is
partitioned into non-overlapping patches, and the mean residual within each
patch is used as its motion score. Patches are sampled according to their
motion-weighted probabilities until the masking ratio reaches 75\%, such that
high-response regions are more likely to be masked. The resulting spatial mask
is shared across all frames to construct a motion-aware tube mask.

The online branch processes the masked sequence and is optimized through
masked reconstruction and temporal contrastive learning. A lightweight
temporal fusion block applies depth-wise temporal convolution and channel-wise
feature transformation at corresponding spatial locations. The momentum target
branch receives the unmasked forward and temporally reversed sequences. Its
parameters are initialized from the online branch and updated exclusively by
exponential moving average. The complete pretraining objective is
\begin{equation}
\mathcal{L}_{\mathrm{ECTMAE}}
=
\mathcal{L}_{\mathrm{rec}}
+
0.5\mathcal{L}_{\mathrm{fwd}}
+
0.1\mathcal{L}_{\mathrm{rev}}.
\end{equation}
After pretraining, only the online 2D encoder is transferred to \method{}.
The temporal fusion block, reconstruction decoder, projection heads, and
momentum target branch are discarded. The pretraining settings as Table \ref{tab:ectmae_hyper}.

\begin{table}[t]
\centering
\caption{ECTMAE pretraining settings.}
\label{tab:ectmae_hyper}
\small
\setlength{\tabcolsep}{4.5pt}
\begin{tabular}{ll}
\toprule
Hyperparameter & Setting \\
\midrule
Online encoder & ConvNeXtV2-Tiny \\
Encoder depths & $(3,3,9,3)$ \\
Encoder dimensions & $(96,192,384,768)$ \\
Input resolution & $256\times256$ \\
Frames per clip & 10 \\
Patch size & $32\times32$ \\
Masking ratio & 75\% \\
Mask sampling & Motion-weighted stochastic sampling \\
Masking pattern & Spatial mask shared across all frames \\
Reconstruction target & Masked image patches only \\
Projection dimension $d$ & 768 \\
Contrastive temperature $\tau$ & 0.07 \\
EMA momentum $\mu$ & 0.996 \\
Loss weights & $(1.0,\,0.5,\,0.1)$ \\
Optimizer / LR / WD & AdamW / $10^{-4}$ / 0.05 \\
Batch size & 32 \\
Temporal fusion & Depth-wise $3\times1\times1$ Conv3D + FFN \\
FFN expansion ratio & 4 \\
Pretraining epochs & 100 \\
\bottomrule
\end{tabular}
\end{table}

\section{PEGM Algorithmic Workflow}
\label{sec:supp_pegm_details}

Algorithm~\ref{alg:pegm} gives the recurrent update; tensor shapes are
summarized in Table~\ref{tab:pegm_notation}.

\paragraph{Features and initialization.}
The encoder provides $1/4$, $1/8$, and $1/16$ features with 96, 192,
and 384 channels. Keys and ResNet-18-based values use the $1/16$ grid
($C_k=64$, $C_v=256$). The initialization head projects each scale to
64 channels, resizes to $1/4$, concatenates, and applies a $3\times3$
convolution, GELU, and a $1\times1$ prediction layer before bilinear
upsampling. Set $C,n,m=0$ and $\gamma=1$. The head's sigmoid mask
conditions the first write, using $\widetilde V_1=V_1$ without the
$\bar G_1$ multiplier. Propagate the final decoded first-frame
probability, not the initialization estimate.

\begin{algorithm}[!t]
\caption{Frame-wise PEGM update}
\label{alg:pegm}
\small
\begin{algorithmic}[1]
\setlength{\itemsep}{0pt}
\setlength{\parsep}{0pt}
\REQUIRE Current key $K_t$, value $V_t$, previous key $K_{t-1}$,
previous prediction $\hat M_{t-1}$, and state $(C_{t-1},n_{t-1},m_{t-1})$.
\ENSURE Updated state $(C_t,n_t,m_t)$ and prediction $\hat M_t$.
\STATE \textit{Normalize adjacent keys along channels.}
\STATE Apply the following normalization to $K_t$ and $K_{t-1}$:
\STATE $\bar K_t=K_t/(\lVert K_t\rVert_{2,c}+\epsilon)$
\STATE $\Delta K_t=\bar K_t-\bar K_{t-1}$
\STATE \textit{Split feature changes into nonnegative branches:}
\STATE $E_t^+=\max(0,\Delta K_t),\quad E_t^-=\max(0,-\Delta K_t)$
\STATE Resize $\hat M_{t-1}$ to the key grid and broadcast over
channels; weight positive events by foreground probability and
negative events by background probability:
\STATE $E_t=\hat M_{t-1}\odot E_t^++(1-\hat M_{t-1})\odot E_t^-$
\STATE \textit{Generate spatial write importance and its mean.}
\STATE Broadcast $\bar K_t$ over objects and sum events over channels:
\STATE $G_t=\sigma\!\left(\phi_e\!\left[\bar K_t\odot
  (1+\sum_c E_{t,c})\right]\right)$
\STATE $\bar G_t=\mathrm{Mean}_p(G_t)$
\STATE Reweight values with unit-mean spatial weights:
\STATE $\widetilde V_t=(1+G_t-\bar G_t)\odot V_t$
\STATE \textit{Obtain object-wise gate pre-activations.}
\STATE Average $K_t\widetilde V_t^\top$ over key channels, apply
separate forget/input projections, and average each projection's
eight outputs to obtain $\widetilde f_t,\widetilde i_t$.
\STATE \textit{Stabilize gates; scale input strength by $\bar G_t$:}
\STATE $m_t=\max\!\left(\log\sigma(\widetilde f_t)+m_{t-1},\widetilde i_t\right)$
\STATE $f_t=\exp\!\left(\log\sigma(\widetilde f_t)+m_{t-1}-m_t\right)$
\STATE $i_t=\exp(\widetilde i_t-m_t)\bar G_t$
\STATE \textit{Update the matrix memory and normalizer:}
\STATE $C_t=f_tC_{t-1}+i_tK_t\widetilde V_t^\top$
\STATE $n_t=f_tn_{t-1}+i_t\mathrm{Mean}_{C_v}
  \!\left(\frac{K_t\widetilde V_t^\top}{\sqrt{C_v}}\right)$
\STATE \textit{Retrieve memory with the current key and normalize:}
\STATE $R_t=\mathrm{LN}\!\left(
  \frac{C_t^\top K_t}{\max(|n_t^\top K_t|,e^{-m_t})+\epsilon}\right)$
\STATE \textit{Fuse current values, decode, and propagate:}
\STATE $\widetilde R_t=R_t+\gamma\odot V_t$
\STATE $\hat M_t=\mathrm{Decode}(\widetilde R_t)$
\RETURN $(C_t,n_t,m_t,\hat M_t)$
\end{algorithmic}
\end{algorithm}

\paragraph{Gate initialization and normalization.}
Both gate projections start with zero weights. Forget bias is 4.5;
input biases follow $\mathcal N(0,0.1^2)$. The eight projection outputs
are averaged, not treated as separate memory heads. The event projection
$\phi_e$ is MLP-style, as in the main paper. LN uses population standard
deviation over value channels, an additive $10^{-6}$ offset, and
channel-wise affine parameters. Shared update gates and consistent
first-frame scaling give $n_t=\mathrm{Mean}_{C_v}(C_t)/\sqrt{C_v}$.

\paragraph{Decoder context.}
The decoder receives the readout, current pixel features, preceding soft
mask, and a 256-channel sensory state. Sixteen learned queries use three
transformer blocks (eight heads; FFN width 2048). The object summary
starts from the first frame and follows $O_t=\rho O_{t-1}+o_t$, with
learnable $\rho$ initialized to 0.95; its update feeds the next step.
The sensory state starts at zero and updates during value encoding
and decoding. Both persist within the sequence. Upsampling uses $1/8$- and $1/4$-scale features.

\begin{table}[!t]
\centering
\caption{PEGM tensors (batch omitted). $N$ is the object count and $P$
the number of spatial locations; $C_k,C_v$ are key/value channel counts.}
\label{tab:pegm_notation}
\small
\setlength{\tabcolsep}{2.5pt}
\renewcommand{\arraystretch}{1.02}
\begin{tabular}{
    p{\dimexpr0.18\linewidth-2\tabcolsep\relax}
    p{\dimexpr0.28\linewidth-2\tabcolsep\relax}
    p{\dimexpr0.54\linewidth-2\tabcolsep\relax}
}
\toprule
Symbol & Shape & Role \\
\midrule
$K_t$ & $C_k\times P$ & Current key for event extraction, memory writing, and retrieval. \\
$\bar K_t$ & $C_k\times P$ & Key normalized along channels at each spatial location. \\
$\Delta K_t$ & $C_k\times P$ & Difference between current and preceding normalized keys. \\
$V_t$ & $N\times C_v\times P$ & Current-frame value conditioned on the preceding soft mask. \\
$\hat M_{t-1}$ & $N\times P$ & Previous decoded probability resized to the key grid. \\
$E_t^+,E_t^-$ & $C_k\times P$ & Nonnegative positive/negative components of feature variation. \\
$E_t$ & $N\times C_k\times P$ & Events conditioned on foreground/background probabilities. \\
$G_t$ & $N\times P$ & Learned spatial importance for current memory writing. \\
$\bar G_t$ & $N\times1\times1$ & Spatial mean of $G_t$, scaling the recurrent input gate. \\
$\widetilde V_t$ & $N\times C_v\times P$ & Value reweighted by $1+G_t-\bar G_t$. \\
$\widetilde f_t,\widetilde i_t$ & $N\times1\times1$ & Object-wise pre-activations projected from the write association. \\
$f_t,i_t$ & $N\times1\times1$ & Stabilized gates for historical retention and current writing. \\
$C_t$ & $N\times C_k\times C_v$ & Matrix accumulating object-aware key--value associations. \\
$n_t$ & $N\times C_k\times1$ & Recurrent normalizer used in the memory-readout denominator. \\
$m_t$ & $N\times1\times1$ & Log-domain stabilizer for the exponential recurrent gates. \\
$R_t$ & $N\times C_v\times P$ & Normalized memory features retrieved using $K_t$. \\
$\widetilde R_t$ & $N\times C_v\times P$ & Readout fused with $V_t$ through channel-wise scale $\gamma$. \\
\bottomrule
\end{tabular}
\end{table}

\begin{table}[t]
    \centering
    \caption{Accuracy and efficiency comparison on CAMUS.}
    \label{tab:dice_camus_params_fps}
    \begingroup
    \small
    \setlength{\tabcolsep}{4pt}
    \renewcommand{\arraystretch}{1.12}
    \begin{tabular}{lccc}
        \toprule
        \textbf{Method} & \textbf{Dice(\%)} & \textbf{FPS} & \textbf{Params (M)} \\
        \midrule
        XMem++      & 93.65 & 50  & 62.19 \\
        VideoMamba  & 91.66 & 172 & 26.00 \\
        LiVOS       & 91.54 & 49  & 35.10 \\
        RS-SSM      & 93.37 & 254 & 20.04 \\
        PKEcho-Net  & 93.43 & 236 & 11.78 \\
        MemSAM      & 92.98 & 28  & 39.65 \\
        SimLVSeg    & 92.79 & 149 & 18.80 \\
        EchoONE     & 93.47 & 32  & 45.18 \\
        GDKVM       & 94.24 & 41  & 35.02 \\
        Ours        & 94.76 & 60  & 39.04 \\
        \bottomrule
    \end{tabular}
    \endgroup
\end{table}

\section{PEGM Notation and State Interpretation}

Table~\ref{tab:pegm_notation} summarizes the principal variables in
the PEGM workflow, including their tensor shapes and functional roles,
where $P$ denotes the number of spatial locations and $N$ the number
of target objects.

\paragraph{Interpretation of phase events.}
The positive and negative branches represent increasing and decreasing
components of normalized feature variation rather than explicit
myocardial contraction and relaxation. Similarly, $G_t$ is a learned
memory-write importance map, not optical flow or a physical displacement
field. The event maps should therefore be interpreted through their
spatial correspondence with changing cardiac anatomy and their effect
on memory updating, rather than as pixel-wise motion estimates.

\section{Evaluation Protocol}

\paragraph{Segmentation metrics.}
Dice and IoU use binarized LV masks. ASSD and HD95 measure symmetric
surface distances, reported in millimeters for CAMUS and pixels for
EchoNet-Dynamic. Metrics are averaged over sampled ED--ES frames
for CAMUS and annotated ED/ES frames for EchoNet-Dynamic.

\paragraph{Prompt-based baselines.}
Only XMem++ uses ground-truth initialization; other baselines use
image-driven initialization. XMem++ propagates from ED to ES and
from ES to ED, scoring each endpoint from the opposite-end prediction
and averaging both predictions at intermediate CAMUS frames.
Prompt masks are neither scored nor used as predictions for
LVEF estimation.
\begin{figure*}
    \centering
    \begin{subfigure}[t]{0.95\textwidth}
        \centering
        \includegraphics[width=\linewidth]{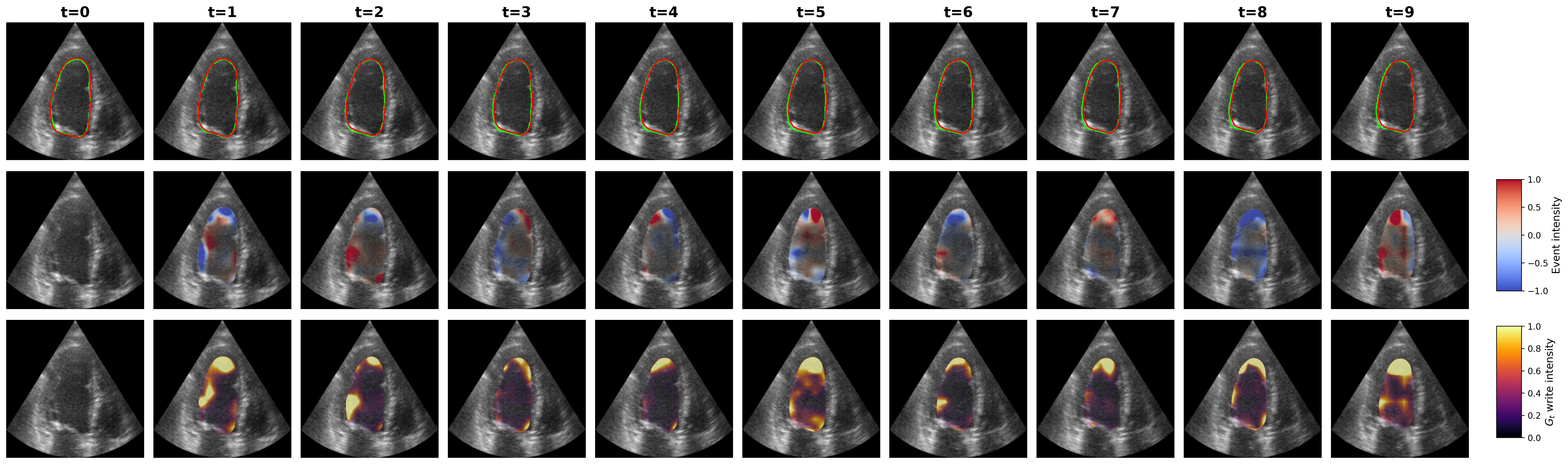}
        \caption{ED$\rightarrow$ES propagation.}
        \label{fig:event_ed_es}
    \end{subfigure}

    \vspace{2mm}

    \begin{subfigure}[t]{0.95\textwidth}
        \centering
        \includegraphics[width=\linewidth]{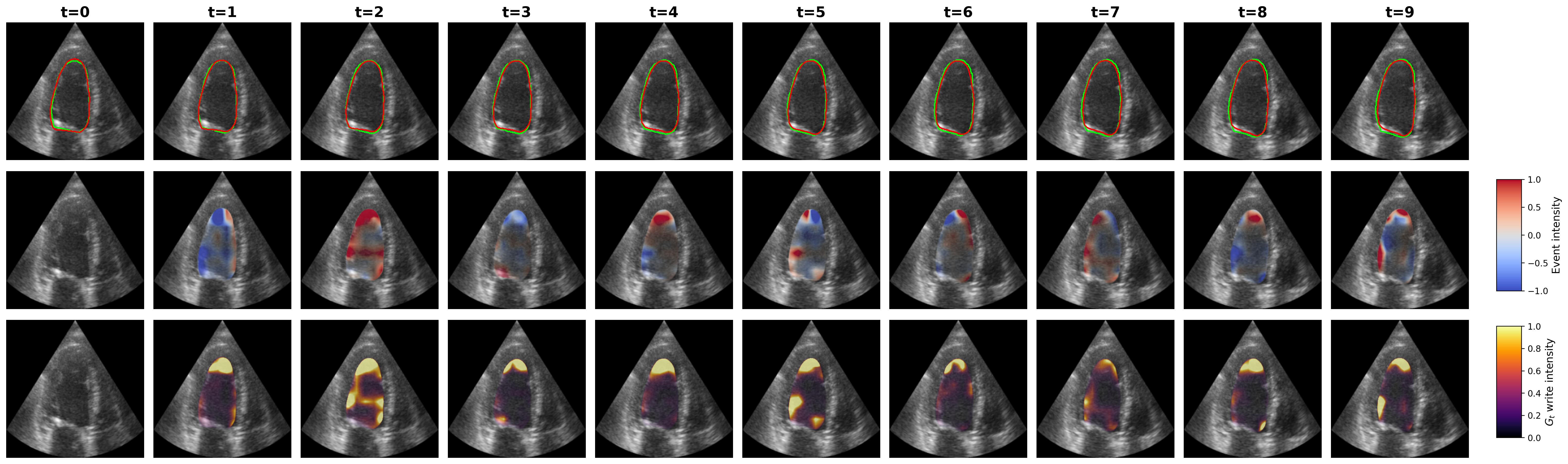}
        \caption{ES$\rightarrow$ED through reversed playback.}
        \label{fig:event_es_ed}
    \end{subfigure}

    \caption{Bidirectional phase-event visualization.
    Rows show predicted LV contours, signed adjacent-frame feature
    changes ($E_t^+$: red; $E_t^-$: blue), and the spatial write gate
    $G_t$ (apricot). Green contours denote ground truth.
    Maps share a normalization rule and fixed color scales within
    each direction.}
    \label{fig:event_vis}
\end{figure*}
\paragraph{Functional assessment.}
CAMUS LVEF uses biplane Simpson estimation from paired A2C/A4C masks;
EchoNet-Dynamic uses the single-view protocol. Predicted and reference
LVEF are computed from predicted and ground-truth contours,
respectively, using the same volume-estimation code. We report
Pearson's $r$ and Bland--Altman statistics, with signed error defined
as predicted minus reference LVEF and bias/SD in percentage points.

\paragraph{Efficiency measurement.}
Table~\ref{tab:dice_camus_params_fps} reports FPS and parameter counts
for all inference-time modules. Timing includes first-frame processing
for every method and uses ten-frame clips, batch size one, FP16
autocast, CUDA synchronization, a fixed warm-up, and repeated
model-forward runs. Data loading, host-to-device transfer, metric
computation, visualization, and file writing are excluded.

\begin{figure*}
    \centering
    \includegraphics[width=0.86\textwidth]{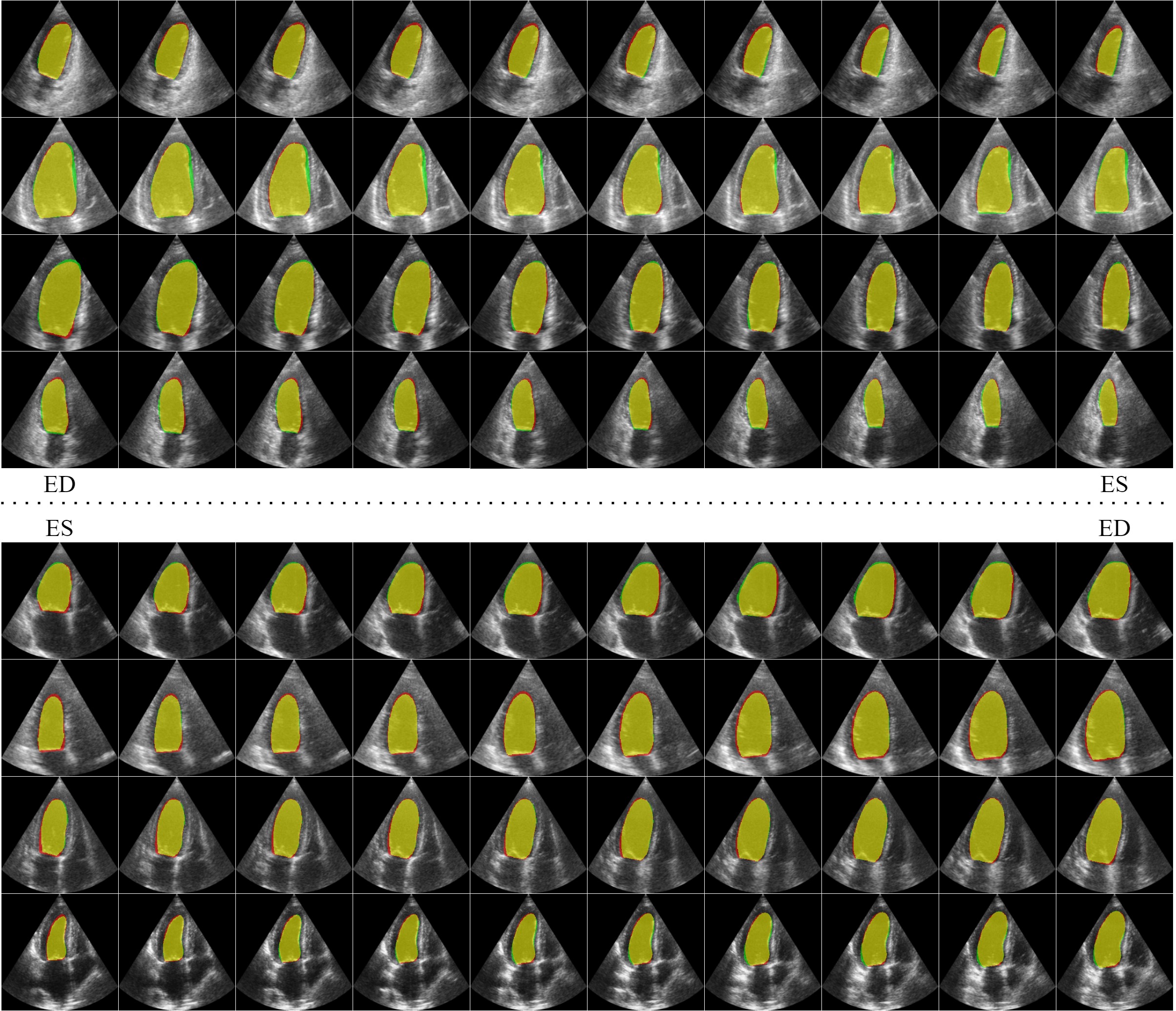}
    \caption{Complete segmentation sequences using the same PEGM
    model in both directions. Upper: ED$\rightarrow$ES.
    Lower: ES$\rightarrow$ED through reversed playback.
    Intermediate predictions are displayed in temporal order.}
    \label{fig:bidirectional_segmentation}
\end{figure*}

\begin{figure*}[t]
    \centering
    \includegraphics[width=0.86\textwidth]{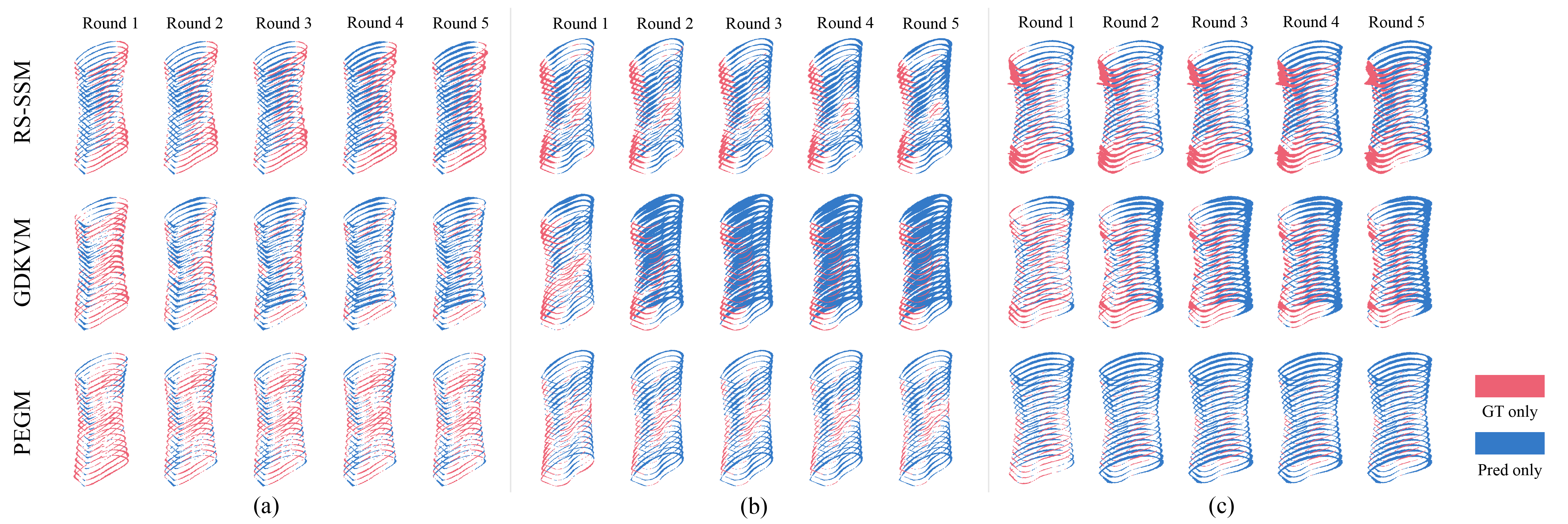}
    \caption{Stacked segmentation errors across five ED--ES--ED playback
rounds for three CAMUS cases, labeled (a)--(c) from left to right.
Within each case, columns correspond to rounds 1--5 and rows show
RS-SSM, GDKVM, and PEGM from top to bottom. Each cell stacks the
frame-wise disagreement regions between the predicted and reference
LV masks for that round, with successive frames offset vertically.
Pink-red indicates prediction-only regions, and blue indicates
reference-only regions.}
    \label{fig:cycle_three_sample_overlay}
\end{figure*}
\section{Bidirectional Phase-Event Visualizations}

Fig.~\ref{fig:event_vis} shows PEGM during ED$\rightarrow$ES and
ES$\rightarrow$ED propagation. Rows display predicted LV contours,
signed phase-event responses, and the spatial gate $G_t$.
Within each direction, shared normalization and fixed color scales
enable temporal comparison.

Event responses concentrate near evolving ventricular boundaries,
where anatomical changes are most pronounced. The gate $G_t$ follows
a similar but more selective distribution, suggesting targeted memory
updates rather than uniform writing across the feature field.
Under temporal reversal, responses adapt while remaining aligned
with the changing LV boundary.

These observations qualitatively support PEGM's sensitivity to
deformation-related feature changes and preferential updating of
motion-associated regions. Events and $G_t$ represent learned feature
variations and write importance, respectively, rather than optical
flow or displacement.

\section{Bidirectional Segmentation Across the Cardiac Cycle}

We visualize complete sequences in both temporal directions.
For ED$\rightarrow$ES, the model initializes at ED and recursively
predicts subsequent frames through ES. For ES$\rightarrow$ED,
the same sequence is reversed and the model initializes at ES.
Both directions use identical parameters and image-driven
first-frame initialization.

Fig.~\ref{fig:bidirectional_segmentation} shows coherent LV contours
along both paths, including intermediate frames with substantial
deformation and partially missing boundaries. The forward results
capture ventricular contraction; the reverse results track its
temporally reversed sequence. These observations support
event-guided propagation in either direction while preserving
anatomical continuity, without direction-specific parameters.
The reverse experiment evaluates reversed playback rather than
naturally acquired diastolic motion.

\section{Repeated-Playback Cycle Experiment}
\label{sec:cycle_experiment}

The main paper reports repeated-playback statistics over the full
CAMUS evaluation set and visualizes one selected source frame from
each of three example videos.
Fig.~\ref{fig:cycle_three_sample_overlay} extends this visualization
to all ten sampled source frames from the same three videos.

\paragraph{Playback protocol.}
Using their main-experiment checkpoints, RS-SSM, GDKVM, and \method{}
replay ten distinct ED--ES frames indexed $0$--$9$. At time $t$,
\begin{equation}
\begin{aligned}
r_t &= t \bmod 18,\\
s_t &= \min(r_t,18-r_t), \qquad t=0,\ldots,90.
\end{aligned}
\label{eq:cycle_playback}
\end{equation}
Five round trips yield 91 frames (90 transitions): ED, ES, and interior
frames have six, five, and ten visits, respectively, without consecutive
duplication at turning points.

Methods share input order and fixed preprocessing, without
visit-dependent perturbations. Each clip is initialized once, with
no state resets across reversals or round trips. \method{} initializes
from an image-predicted mask, not a ground-truth prompt.

\paragraph{Dataset-level statistics.}
Each visit uses the same source-frame reference. Dice drop
(first minus later) and HD95 rise (later minus first) are averaged
over later visits, then source frames and views within each patient,
and finally patients. Positive values indicate degradation.

\paragraph{Same-source error-occurrence maps and frame-by-frame results.}
The main-paper visualization and
Fig.~\ref{fig:cycle_three_sample_overlay}
present complementary results for the same three example videos
(two A2C and one A4C).

For each video, the main-paper figure selects one source frame
and overlays its prediction--reference differences across five
playback cycles. At each visit, the binary prediction is compared
with the same reference left ventricular (LV) mask.
Let $\hat M^{(j)}(x)$ denote the prediction at pixel $x$ on the
$j$th visit included in the overlay, and let $M(x)$ denote
the reference mask. Over the $J$ visits included in that overlay,
we count prediction-only errors (false positives) and
reference-only errors (false negatives):
\begin{equation}
\begin{aligned}
c_{+}(x)
&=\sum_{j=1}^{J}
\mathbf{1}[\hat M^{(j)}(x)=1,\ M(x)=0],\\
c_{-}(x)
&=\sum_{j=1}^{J}
\mathbf{1}[\hat M^{(j)}(x)=0,\ M(x)=1].
\end{aligned}
\label{eq:cycle_difference_counts}
\end{equation}
Here, $\mathbf{1}[\cdot]$ is the indicator function.
For a nonzero error count $c$, the opacity is defined as
\begin{equation}
\alpha(c,J)=0.22+0.78
\left(\frac{c-1}{\max(J-1,1)}\right)^{1.8}.
\label{eq:cycle_opacity}
\end{equation}
Pixels with zero error occurrences are transparent.
Prediction-only errors are shown in pink-red, and
reference-only errors are shown in blue.
Opacity encodes the recurrence of each error across visits
to the selected source frame.
This error-count and opacity encoding is used only for
the main-paper visualization.

Fig.~\ref{fig:cycle_three_sample_overlay} instead presents
the frame-by-frame ground-truth and prediction results
across all five playback cycles for the same three videos,
covering all ten sampled source frames in each video.
Each column corresponds to one playback cycle, with the
results for the ten source frames vertically offset and stacked.
Ground-truth masks are shown in blue and predicted masks in red,
using fixed colors without opacity encoding.
These panels display the masks for each frame and cycle,
rather than accumulated prediction--reference differences.
Each case uses a common crop across methods.

\end{document}